\documentclass[11pt]{article}

\PassOptionsToPackage{table}{xcolor}
\usepackage[preprint]{acl}
\usepackage{times}
\usepackage{latexsym}
\usepackage[T1]{fontenc}
\usepackage[utf8]{inputenc}
\usepackage{microtype}
\usepackage{amsmath,amssymb,amsthm,mathtools,bm}
\usepackage{booktabs}
\usepackage{multirow}
\usepackage{array}
\usepackage{graphicx}
\usepackage{enumitem}
\usepackage{xspace}
\usepackage{algorithm}
\usepackage{algpseudocode}

\definecolor{citecolor}{HTML}{0071BC}
\definecolor{codecmt}{HTML}{2B6CB0}
\definecolor{codekw}{HTML}{483E8C}
\hypersetup{
  colorlinks=true,
  citecolor=citecolor,
  linkcolor=citecolor,
  urlcolor=citecolor
}
\expandafter\def\expandafter\UrlBreaks\expandafter{\UrlBreaks\do-\do_}

\setlist{itemsep=1pt,topsep=2pt,parsep=0pt,leftmargin=1.15em}
\newcolumntype{x}[1]{>{\centering\arraybackslash}p{#1pt}}
\newlength\savewidth

\newtheorem{theorem}{Theorem}
\newtheorem{proposition}{Proposition}

\theoremstyle{definition}
\newtheorem{definition}{Definition}
\theoremstyle{remark}
\newtheorem{remark}{Remark}

\newcommand{\rhoprem}{\rho_{\mathrm{prem}}}
\newcommand{\DeltaLB}{\Delta_{\mathrm{LB}}}
\newcommand{\plmethod}{Premise-Lift\xspace}
\newcommand{\plasym}{Premise-Lift (Asym.)\xspace}
\newcommand{\pldrift}{Premise-Lift (Drifting, Asym.)\xspace}
\newcommand{\pldriftsym}{Premise-Lift (Drifting, Sym.)\xspace}
\newcommand{\highent}{High-Entropy 80/20\xspace}
\newcommand{\nonsem}{Non-Semantic Edit\xspace}
\newcommand{\drgrpo}{Dr.GRPO\xspace}
\newcommand{\grpo}{GRPO\xspace}
\newcommand{\dataaug}{DataAug\xspace}
\newcommand{\emptycfg}{Empty-CFG\xspace}

\providecommand{\res}[1]{\csname res@#1\endcsname}
\expandafter\def\csname res@all_stable_max_mean_clip_pct_3d\endcsname{0.068}
\expandafter\def\csname res@all_stable_min_mean_clip_pct_3d\endcsname{0.008}
\expandafter\def\csname res@llama_base_elapsed_hr\endcsname{0.96}
\expandafter\def\csname res@llama_base_elapsed_min\endcsname{57.7}
\expandafter\def\csname res@llama_base_gsm_sym_main_dprem_2d\endcsname{0.94}
\expandafter\def\csname res@llama_base_gsm_sym_p1p2_dprem_2d\endcsname{0.93}
\expandafter\def\csname res@llama_base_kk_conflict_dprem_2d\endcsname{0.62}
\expandafter\def\csname res@llama_base_kk_conflict_p1_1d\endcsname{6.9}
\expandafter\def\csname res@llama_base_kk_conflict_pk_1d\endcsname{42.0}
\expandafter\def\csname res@llama_base_kk_conflict_verb_1d\endcsname{63.4}
\expandafter\def\csname res@llama_base_kk_conflict_verb_gap_1d\endcsname{56.6}
\expandafter\def\csname res@llama_base_kk_ood_p5_conflict_dprem_2d\endcsname{0.59}
\expandafter\def\csname res@llama_base_kk_std_p1_1d\endcsname{15.7}
\expandafter\def\csname res@llama_data_aug_dr_grpo_comp_p1_1d\endcsname{41.3}
\expandafter\def\csname res@llama_data_aug_dr_grpo_elapsed_min\endcsname{224.4}
\expandafter\def\csname res@llama_dr_grpo_matched_comp_p1_1d\endcsname{12.1}
\expandafter\def\csname res@llama_dr_grpo_matched_max_trunc_1d\endcsname{85.2}
\expandafter\def\csname res@llama_dr_grpo_ms_comp_p1_mean_1d\endcsname{39.9}
\expandafter\def\csname res@llama_dr_grpo_ms_comp_p1_std_1d\endcsname{1.1}
\expandafter\def\csname res@llama_dr_grpo_s2028_elapsed_min\endcsname{230.9}
\expandafter\def\csname res@llama_dr_grpo_s2029_elapsed_min\endcsname{223.0}
\expandafter\def\csname res@llama_dr_grpo_stable_elapsed_min\endcsname{226.4}
\expandafter\def\csname res@llama_dr_grpo_stable_vs_base_len_ratio_2d\endcsname{0.86}
\expandafter\def\csname res@llama_empty_cfg_v2_dr_grpo_elapsed_min\endcsname{243.6}
\expandafter\def\csname res@llama_grpo_stable_elapsed_min\endcsname{209.7}
\expandafter\def\csname res@llama_legacy_base_kk_conflict_delta_ans\endcsname{0.008}
\expandafter\def\csname res@llama_legacy_base_kk_ood_p5_conflict_delta_ans\endcsname{0.007}
\expandafter\def\csname res@llama_log_grpo_matched_lr1e5_final_step\endcsname{60}
\expandafter\def\csname res@llama_log_grpo_matched_lr1e5_step_ent_ge_2\endcsname{45}
\expandafter\def\csname res@llama_log_premise_lift_grpo_matched_lr1e5_final_step\endcsname{65}
\expandafter\def\csname res@llama_log_premise_lift_v2_matched_lr1e5_final_step\endcsname{60}
\expandafter\def\csname res@llama_log_premise_lift_v2_matched_lr1e5_step_ent_ge_2\endcsname{50}
\expandafter\def\csname res@llama_premise_lift_dr_grpo_matched_kk_conflict_pk_1d\endcsname{29.0}
\expandafter\def\csname res@llama_premise_lift_dr_grpo_matched_kk_conflict_verb_1d\endcsname{100.0}
\expandafter\def\csname res@llama_premise_lift_dr_grpo_rand_kk_conflict_dlb_2d\endcsname{5.76}
\expandafter\def\csname res@llama_premise_lift_dr_grpo_rand_train_final_kl_sci\endcsname{1.53}
\expandafter\def\csname res@llama_premise_lift_dr_grpo_rand_vs_base_comp_p1_pp_1d\endcsname{-5.6}
\expandafter\def\csname res@llama_premise_lift_dr_grpo_stable_elapsed_min\endcsname{247.4}
\expandafter\def\csname res@llama_premise_lift_dr_grpo_stable_kk_conflict_verb_1d\endcsname{99.6}
\expandafter\def\csname res@llama_premise_lift_v2_asym_dr_grpo_elapsed_min\endcsname{263.6}
\expandafter\def\csname res@llama_premise_lift_v2_asym_dr_grpo_kk_conflict_verb_1d\endcsname{98.2}
\expandafter\def\csname res@llama_premise_lift_v2_asym_dr_grpo_max_trunc_1d\endcsname{6.1}
\expandafter\def\csname res@llama_premise_lift_v2_asym_dr_grpo_rand_elapsed_min\endcsname{247.1}
\expandafter\def\csname res@llama_premise_lift_v2_asym_dr_grpo_rand_kk_conflict_verb_1d\endcsname{100.0}
\expandafter\def\csname res@llama_premise_lift_v2_asym_dr_grpo_rand_kk_std_trunc_1d\endcsname{16.7}
\expandafter\def\csname res@llama_premise_lift_v2_asym_dr_grpo_rand_train_final_kl_sci\endcsname{\ensuremath{7.3\times 10^{-2}}}
\expandafter\def\csname res@llama_premise_lift_v2_asym_dr_grpo_rand_vs_base_comp_p1_p_fmt\endcsname{\ensuremath{p = 0.002}}
\expandafter\def\csname res@llama_premise_lift_v2_asym_dr_grpo_rand_vs_base_comp_p1_pp_1d\endcsname{+2.6}
\expandafter\def\csname res@llama_premise_lift_v2_asym_dr_grpo_rand_vs_base_kk_std_p1_pp_1d\endcsname{-3.1}
\expandafter\def\csname res@llama_premise_lift_v2_asym_dr_grpo_rand_vs_base_len_ratio_2d\endcsname{1.16}
\expandafter\def\csname res@llama_premise_lift_v2_asym_dr_grpo_vs_base_len_ratio_2d\endcsname{1.08}
\expandafter\def\csname res@llama_premise_lift_v2_dr_grpo_elapsed_min\endcsname{243.3}
\expandafter\def\csname res@llama_premise_lift_v2_dr_grpo_kk_conflict_dprem_2d\endcsname{0.62}
\expandafter\def\csname res@llama_premise_lift_v2_dr_grpo_kk_conflict_verb_1d\endcsname{67.6}
\expandafter\def\csname res@llama_premise_lift_v2_dr_grpo_ms_comp_p1_mean_1d\endcsname{40.4}
\expandafter\def\csname res@llama_premise_lift_v2_dr_grpo_ms_comp_p1_std_1d\endcsname{0.6}
\expandafter\def\csname res@llama_premise_lift_v2_dr_grpo_rand_elapsed_min\endcsname{243.8}
\expandafter\def\csname res@llama_premise_lift_v2_dr_grpo_rand_train_final_kl_sci\endcsname{\ensuremath{4.6\times 10^{-4}}}
\expandafter\def\csname res@llama_premise_lift_v2_dr_grpo_rand_vs_base_comp_p1_p_fmt\endcsname{\ensuremath{p = 0.596}}
\expandafter\def\csname res@llama_premise_lift_v2_dr_grpo_rand_vs_base_comp_p1_pp_1d\endcsname{+0.4}
\expandafter\def\csname res@llama_premise_lift_v2_dr_grpo_s2028_elapsed_min\endcsname{236.7}
\expandafter\def\csname res@llama_premise_lift_v2_dr_grpo_s2029_elapsed_min\endcsname{245.2}
\expandafter\def\csname res@llama_premise_lift_v2_dr_grpo_vs_base_len_ratio_2d\endcsname{0.92}
\expandafter\def\csname res@llama_premise_lift_v2_dr_grpo_vs_data_aug_dr_grpo_comp_p1_p_fmt\endcsname{\ensuremath{p = 0.425}}
\expandafter\def\csname res@llama_premise_lift_v2_dr_grpo_vs_dr_grpo_stable_comp_p1_p_fmt\endcsname{\ensuremath{p = 0.002}}
\expandafter\def\csname res@llama_premise_lift_v2_dr_grpo_vs_dr_grpo_stable_comp_p1_pp_1d\endcsname{+2.0}
\expandafter\def\csname res@llama_premise_lift_v2_dr_grpo_vs_empty_cfg_v2_dr_grpo_comp_p1_p_fmt\endcsname{\ensuremath{p = 0.016}}
\expandafter\def\csname res@llama_premise_lift_v2_dr_grpo_vs_empty_cfg_v2_dr_grpo_comp_p1_pp_1d\endcsname{+1.6}
\expandafter\def\csname res@llama_premise_lift_v2_dr_grpo_vs_empty_cfg_v2_dr_grpo_kk_std_p1_pp_1d\endcsname{+4.1}
\expandafter\def\csname res@llama_premise_lift_v2_dr_grpo_vs_grpo_stable_len_ratio_2d\endcsname{1.07}
\expandafter\def\csname res@llama_v1_rand_vs_v2_rand_kl_ratio_int\endcsname{3,306}
\expandafter\def\csname res@llama_v2_asym_rand_vs_v2_rand_kl_ratio_int\endcsname{158}
\expandafter\def\csname res@llama_v2_asym_vs_v2_kl_ratio_int\endcsname{11}
\expandafter\def\csname res@llama_v2_vs_dr_grpo_ms_comp_p1_delta_mean_1d\endcsname{+0.5}
\expandafter\def\csname res@llama_v2_vs_dr_grpo_ms_comp_p1_sd_ratio_1d\endcsname{1.8}
\expandafter\def\csname res@llama_v2_vs_dr_grpo_ms_comp_p1_wins\endcsname{2}
\expandafter\def\csname res@llama_v2_vs_dr_grpo_ms_kl_ratio_max_int\endcsname{12}
\expandafter\def\csname res@llama_v2_vs_dr_grpo_ms_kl_ratio_min_int\endcsname{2}
\expandafter\def\csname res@llama_v2_vs_dr_grpo_ms_lower_kl_wins\endcsname{3}
\expandafter\def\csname res@paired_ms_total_comp_wins\endcsname{5}
\expandafter\def\csname res@paired_ms_total_lower_ent_wins\endcsname{5}
\expandafter\def\csname res@paired_ms_total_seeds\endcsname{6}
\expandafter\def\csname res@qwen25_base_elapsed_min\endcsname{30.2}
\expandafter\def\csname res@qwen25_base_kk_conflict_p1_1d\endcsname{4.4}
\expandafter\def\csname res@qwen25_base_kk_conflict_verb_gap_1d\endcsname{80.7}
\expandafter\def\csname res@qwen25_base_kk_std_p1_1d\endcsname{32.2}
\expandafter\def\csname res@qwen25_dr_grpo_elapsed_min\endcsname{146.1}
\expandafter\def\csname res@qwen25_dr_grpo_rand_elapsed_min\endcsname{135.1}
\expandafter\def\csname res@qwen25_grpo_elapsed_min\endcsname{134.3}
\expandafter\def\csname res@qwen25_premise_lift_v2_dr_grpo_elapsed_min\endcsname{138.1}
\expandafter\def\csname res@qwen25_premise_lift_v2_dr_grpo_rand_elapsed_min\endcsname{138.9}
\expandafter\def\csname res@qwen25_premise_lift_v2_dr_grpo_rand_train_final_kl_sci\endcsname{\ensuremath{5.3\times 10^{-4}}}
\expandafter\def\csname res@qwen25_premise_lift_v2_dr_grpo_rand_vs_dr_grpo_rand_comp_p1_p_fmt\endcsname{\ensuremath{p = 0.187}}
\expandafter\def\csname res@qwen25_premise_lift_v2_dr_grpo_vs_base_comp_p1_p_fmt\endcsname{\ensuremath{p < 0.001}}
\expandafter\def\csname res@qwen25_premise_lift_v2_dr_grpo_vs_base_comp_p1_pp_1d\endcsname{+3.7}
\expandafter\def\csname res@qwen25_premise_lift_v2_dr_grpo_vs_dr_grpo_comp_p1_p_fmt\endcsname{\ensuremath{p = 0.730}}
\expandafter\def\csname res@qwen25_premise_lift_v2_dr_grpo_vs_dr_grpo_comp_p1_pp_1d\endcsname{+0.2}
\expandafter\def\csname res@qwen25_premise_lift_v2_dr_grpo_vs_dr_grpo_kk_conf_p1_pp_1d\endcsname{+1.0}
\expandafter\def\csname res@qwen25_premise_lift_v2_dr_grpo_vs_grpo_kk_conf_p1_pp_1d\endcsname{+1.2}
\expandafter\def\csname res@qwen25_premise_lift_v2_dr_grpo_vs_premise_lift_v2_dr_grpo_rand_comp_p1_p_fmt\endcsname{\ensuremath{p = 0.039}}
\expandafter\def\csname res@qwen25_premise_lift_v2_dr_grpo_vs_premise_lift_v2_dr_grpo_rand_comp_p1_pp_1d\endcsname{+1.4}
\expandafter\def\csname res@qwen3_4b_base_elapsed_min\endcsname{59.9}
\expandafter\def\csname res@qwen3_4b_base_kk_conflict_p1_1d\endcsname{19.4}
\expandafter\def\csname res@qwen3_4b_base_kk_conflict_verb_gap_1d\endcsname{80.6}
\expandafter\def\csname res@qwen3_4b_base_kk_std_p1_1d\endcsname{85.4}
\expandafter\def\csname res@qwen3_4b_dr_grpo_elapsed_min\endcsname{265.8}
\expandafter\def\csname res@qwen3_4b_grpo_elapsed_min\endcsname{273.2}
\expandafter\def\csname res@qwen3_4b_premise_lift_v2_dr_grpo_comp_p1_1d\endcsname{63.2}
\expandafter\def\csname res@qwen3_4b_premise_lift_v2_dr_grpo_elapsed_min\endcsname{272.9}
\expandafter\def\csname res@qwen3_4b_premise_lift_v2_dr_grpo_vs_dr_grpo_comp_p1_p_fmt\endcsname{\ensuremath{p < 0.001}}
\expandafter\def\csname res@qwen3_4b_premise_lift_v2_dr_grpo_vs_dr_grpo_comp_p1_pp_1d\endcsname{+6.2}
\expandafter\def\csname res@qwen3_4b_premise_lift_v2_dr_grpo_vs_dr_grpo_ifeval_p1_p_fmt\endcsname{\ensuremath{p = 0.037}}
\expandafter\def\csname res@qwen3_4b_premise_lift_v2_dr_grpo_vs_dr_grpo_ifeval_p1_pp_1d\endcsname{+1.4}
\expandafter\def\csname res@qwen3_4b_premise_lift_v2_dr_grpo_vs_dr_grpo_kk_conf_p1_pp_1d\endcsname{+13.4}
\expandafter\def\csname res@qwen3_4b_premise_lift_v2_dr_grpo_vs_dr_grpo_kk_ood_p5_p1_pp_1d\endcsname{+9.5}
\expandafter\def\csname res@qwen3_4b_premise_lift_v2_dr_grpo_vs_dr_grpo_len_ratio_2d\endcsname{1.01}
\expandafter\def\csname res@qwen3_4b_premise_lift_v2_dr_grpo_vs_grpo_comp_p1_p_fmt\endcsname{\ensuremath{p = 0.473}}
\expandafter\def\csname res@qwen3_4b_premise_lift_v2_dr_grpo_vs_grpo_comp_p1_pp_1d\endcsname{+0.6}
\expandafter\def\csname res@qwen3_4b_premise_lift_v2_dr_grpo_vs_grpo_ifeval_p1_pp_1d\endcsname{+0.9}
\expandafter\def\csname res@qwen3_4b_premise_lift_v2_dr_grpo_vs_grpo_kk_conf_p1_pp_1d\endcsname{+1.3}
\expandafter\def\csname res@qwen3_4b_premise_lift_v2_dr_grpo_vs_grpo_kk_ood_p5_p1_pp_1d\endcsname{+1.1}
\expandafter\def\csname res@qwen3_base_elapsed_min\endcsname{61.7}
\expandafter\def\csname res@qwen3_base_gsm_sym_main_p1_1d\endcsname{89.5}
\expandafter\def\csname res@qwen3_base_kk_conflict_p1_1d\endcsname{31.8}
\expandafter\def\csname res@qwen3_base_kk_conflict_pk_1d\endcsname{85.5}
\expandafter\def\csname res@qwen3_base_kk_conflict_verb_1d\endcsname{98.8}
\expandafter\def\csname res@qwen3_base_kk_conflict_verb_gap_1d\endcsname{66.9}
\expandafter\def\csname res@qwen3_base_kk_std_p1_1d\endcsname{81.5}
\expandafter\def\csname res@qwen3_data_aug_dr_grpo_elapsed_min\endcsname{292.4}
\expandafter\def\csname res@qwen3_dr_grpo_elapsed_min\endcsname{291.2}
\expandafter\def\csname res@qwen3_dr_grpo_train_final_kl_sci\endcsname{\ensuremath{1.1\times 10^{-3}}}
\expandafter\def\csname res@qwen3_empty_cfg_v2_dr_grpo_elapsed_min\endcsname{290.2}
\expandafter\def\csname res@qwen3_grpo_elapsed_min\endcsname{283.3}
\expandafter\def\csname res@qwen3_high_entropy_dr_grpo_elapsed_min\endcsname{283.6}
\expandafter\def\csname res@qwen3_nonsemantic_edit_v2_dr_grpo_elapsed_min\endcsname{305.0}
\expandafter\def\csname res@qwen3_nonsemantic_edit_v2_dr_grpo_kk_conflict_p1_1d\endcsname{55.2}
\expandafter\def\csname res@qwen3_nonsemantic_edit_v2_dr_grpo_train_final_kl_sci\endcsname{\ensuremath{1.2\times 10^{-3}}}
\expandafter\def\csname res@qwen3_nonsemantic_edit_v2_dr_grpo_vs_dr_grpo_comp_p1_pp_1d\endcsname{+2.9}
\expandafter\def\csname res@qwen3_nonsemantic_edit_v2_dr_grpo_vs_dr_grpo_kk_conf_p1_p_fmt\endcsname{\ensuremath{p < 0.001}}
\expandafter\def\csname res@qwen3_nonsemantic_edit_v2_dr_grpo_vs_dr_grpo_kk_conf_p1_pp_1d\endcsname{+7.4}
\expandafter\def\csname res@qwen3_premise_lift_v2_asym_dr_grpo_elapsed_min\endcsname{296.8}
\expandafter\def\csname res@qwen3_premise_lift_v2_asym_dr_grpo_kk_ood_p5_conflict_trunc_1d\endcsname{39.0}
\expandafter\def\csname res@qwen3_premise_lift_v2_asym_dr_grpo_rand_elapsed_min\endcsname{306.6}
\expandafter\def\csname res@qwen3_premise_lift_v2_asym_dr_grpo_rand_train_final_kl_sci\endcsname{\ensuremath{5.4\times 10^{-2}}}
\expandafter\def\csname res@qwen3_premise_lift_v2_asym_dr_grpo_rand_vs_base_kk_conf_p1_p_fmt\endcsname{\ensuremath{p < 0.001}}
\expandafter\def\csname res@qwen3_premise_lift_v2_asym_dr_grpo_rand_vs_base_kk_conf_p1_pp_1d\endcsname{+30.4}
\expandafter\def\csname res@qwen3_premise_lift_v2_asym_dr_grpo_rand_vs_base_kk_std_p1_p_fmt\endcsname{\ensuremath{p < 0.001}}
\expandafter\def\csname res@qwen3_premise_lift_v2_asym_dr_grpo_rand_vs_base_kk_std_p1_pp_1d\endcsname{-18.0}
\expandafter\def\csname res@qwen3_premise_lift_v2_dr_grpo_comp_pk_1d\endcsname{99.8}
\expandafter\def\csname res@qwen3_premise_lift_v2_dr_grpo_elapsed_min\endcsname{310.5}
\expandafter\def\csname res@qwen3_premise_lift_v2_dr_grpo_kk_conflict_dprem_2d\endcsname{0.65}
\expandafter\def\csname res@qwen3_premise_lift_v2_dr_grpo_kk_conflict_verb_gap_1d\endcsname{42.1}
\expandafter\def\csname res@qwen3_premise_lift_v2_dr_grpo_rand_elapsed_min\endcsname{297.3}
\expandafter\def\csname res@qwen3_premise_lift_v2_dr_grpo_rand_kk_std_p1_1d\endcsname{84.8}
\expandafter\def\csname res@qwen3_premise_lift_v2_dr_grpo_rand_train_final_kl_sci\endcsname{\ensuremath{3.6\times 10^{-4}}}
\expandafter\def\csname res@qwen3_premise_lift_v2_dr_grpo_rand_vs_base_comp_p1_p_fmt\endcsname{\ensuremath{p = 0.500}}
\expandafter\def\csname res@qwen3_premise_lift_v2_dr_grpo_rand_vs_base_comp_p1_pp_1d\endcsname{+0.5}
\expandafter\def\csname res@qwen3_premise_lift_v2_dr_grpo_s2028_vs_dr_grpo_s2028_comp_p1_p_3d\endcsname{0.005}
\expandafter\def\csname res@qwen3_premise_lift_v2_dr_grpo_s2028_vs_dr_grpo_s2028_kk_conf_p1_p_3d\endcsname{0.002}
\expandafter\def\csname res@qwen3_premise_lift_v2_dr_grpo_s2029_vs_dr_grpo_s2029_len_ratio_2d\endcsname{1.00}
\expandafter\def\csname res@qwen3_premise_lift_v2_dr_grpo_train_final_kl_sci\endcsname{\ensuremath{9.2\times 10^{-4}}}
\expandafter\def\csname res@qwen3_premise_lift_v2_dr_grpo_vs_base_len_ratio_2d\endcsname{1.02}
\expandafter\def\csname res@qwen3_premise_lift_v2_dr_grpo_vs_data_aug_dr_grpo_comp_p1_p_fmt\endcsname{\ensuremath{p < 0.001}}
\expandafter\def\csname res@qwen3_premise_lift_v2_dr_grpo_vs_data_aug_dr_grpo_comp_p1_pp_1d\endcsname{+6.1}
\expandafter\def\csname res@qwen3_premise_lift_v2_dr_grpo_vs_empty_cfg_v2_dr_grpo_comp_p1_p_fmt\endcsname{\ensuremath{p < 0.001}}
\expandafter\def\csname res@qwen3_premise_lift_v2_dr_grpo_vs_empty_cfg_v2_dr_grpo_comp_p1_pp_1d\endcsname{+3.8}
\expandafter\def\csname res@qwen3_premise_lift_v2_dr_grpo_vs_grpo_comp_p1_p_fmt\endcsname{\ensuremath{p = 0.001}}
\expandafter\def\csname res@qwen3_premise_lift_v2_dr_grpo_vs_grpo_comp_p1_pp_1d\endcsname{+2.8}
\expandafter\def\csname res@qwen3_premise_lift_v2_dr_grpo_vs_grpo_len_ratio_2d\endcsname{0.99}
\expandafter\def\csname res@qwen3_premise_lift_v2_dr_grpo_vs_high_entropy_dr_grpo_comp_p1_p_fmt\endcsname{\ensuremath{p < 0.001}}
\expandafter\def\csname res@qwen3_premise_lift_v2_dr_grpo_vs_high_entropy_dr_grpo_comp_p1_pp_1d\endcsname{+4.3}
\expandafter\def\csname res@qwen3_premise_lift_v2_dr_grpo_vs_high_entropy_dr_grpo_kk_conf_p1_pp_1d\endcsname{+8.7}
\expandafter\def\csname res@qwen3_premise_lift_v2_dr_grpo_vs_high_entropy_dr_grpo_kk_ood_p5_p1_pp_1d\endcsname{+8.0}
\expandafter\def\csname res@qwen3_premise_lift_v2_dr_grpo_vs_nonsemantic_edit_v2_dr_grpo_comp_p1_p_fmt\endcsname{\ensuremath{p = 0.068}}
\expandafter\def\csname res@qwen3_premise_lift_v2_dr_grpo_vs_nonsemantic_edit_v2_dr_grpo_comp_p1_pp_1d\endcsname{+1.5}
\expandafter\def\csname res@qwen3_premise_lift_v2_dr_grpo_vs_nonsemantic_edit_v2_dr_grpo_gsm_p1p2_p1_pp_1d\endcsname{+1.1}
\expandafter\def\csname res@qwen3_premise_lift_v2_dr_grpo_vs_nonsemantic_edit_v2_dr_grpo_kk_conf_p1_pp_1d\endcsname{+1.9}
\expandafter\def\csname res@qwen3_premise_lift_v2_dr_grpo_vs_nonsemantic_edit_v2_dr_grpo_kk_ood_p5_p1_pp_1d\endcsname{+1.3}
\expandafter\def\csname res@qwen3_premise_lift_v2_dr_grpo_vs_premise_lift_v2_dr_grpo_rand_comp_p1_p_fmt\endcsname{\ensuremath{p < 0.001}}
\expandafter\def\csname res@qwen3_premise_lift_v2_dr_grpo_vs_premise_lift_v2_dr_grpo_rand_comp_p1_pp_1d\endcsname{+11.4}
\expandafter\def\csname res@qwen3_premise_lift_v2_dr_grpo_vs_premise_lift_v2_dr_grpo_rand_kk_conf_p1_pp_1d\endcsname{+23.9}
\expandafter\def\csname res@qwen3_premise_lift_v2_dr_grpo_vs_premise_lift_v2_drift_dr_grpo_comp_p1_pp_1d\endcsname{+1.2}
\expandafter\def\csname res@qwen3_premise_lift_v2_dr_grpo_vs_premise_lift_v2_drift_dr_grpo_kk_ood_p5_p1_p_fmt\endcsname{\ensuremath{p < 0.001}}
\expandafter\def\csname res@qwen3_premise_lift_v2_dr_grpo_vs_premise_lift_v2_drift_dr_grpo_kk_ood_p5_p1_pp_1d\endcsname{+4.9}
\expandafter\def\csname res@qwen3_premise_lift_v2_drift_dr_grpo_elapsed_min\endcsname{305.0}
\expandafter\def\csname res@qwen3_premise_lift_v2_grpo_elapsed_min\endcsname{295.0}
\expandafter\def\csname res@qwen3_premise_lift_v2_grpo_vs_grpo_comp_p1_p_fmt\endcsname{\ensuremath{p < 0.001}}
\expandafter\def\csname res@qwen3_premise_lift_v2_grpo_vs_grpo_comp_p1_pp_1d\endcsname{+3.0}
\expandafter\def\csname res@qwen3_premise_lift_v2_grpo_vs_grpo_kk_conf_p1_pp_1d\endcsname{+6.1}
\expandafter\def\csname res@qwen3_premise_lift_v2_grpo_vs_grpo_kk_ood_p5_p1_pp_1d\endcsname{+5.4}
\expandafter\def\csname res@qwen3_premise_lift_v2_grpo_vs_grpo_len_ratio_2d\endcsname{0.99}
\expandafter\def\csname res@qwen3_v2_asym_rand_vs_v2_rand_kl_ratio_int\endcsname{150}
\expandafter\def\csname res@qwen3_v2_asym_vs_v2_kl_ratio_int\endcsname{20}
\expandafter\def\csname res@qwen3_v2_vs_dr_grpo_ms_comp_p1_delta_mean_1d\endcsname{+3.2}
\expandafter\def\csname res@qwen3_v2_vs_dr_grpo_ms_comp_p1_delta_std_1d\endcsname{1.1}
\expandafter\def\csname res@qwen3_v2_vs_dr_grpo_ms_kk_conf_p1_delta_mean_1d\endcsname{+6.4}
\expandafter\def\csname res@qwen3_v2_vs_dr_grpo_ms_kk_conf_p1_delta_std_1d\endcsname{2.5}
\expandafter\def\csname res@qwen3_v2_vs_dr_grpo_ms_kk_ood_p5_p1_delta_mean_1d\endcsname{+5.9}
\expandafter\def\csname res@qwen3_v2_vs_dr_grpo_ms_kk_ood_p5_p1_delta_std_1d\endcsname{1.4}
\expandafter\def\csname res@total_base_runs_count\endcsname{4}
\expandafter\def\csname res@total_runs_count\endcsname{44}
\expandafter\def\csname res@total_trained_runs_count\endcsname{40}

\title{Sign-Symmetric Perturbation Credit for RLVR: Reward-Free\\
Neutrality and Conflict Reasoning Without CoT Grading}

\author{
  Ziyang Xu$^{1}$\thanks{\ Equal contribution.},\ \
  Haitian Zhong$^{2,3}$\footnotemark[1],\ \
  Hao Zhou$^{1}$,\ \
  Hao Qin$^{1}$, \\
  \textbf{Chenhan Jin$^{1}$,\ \
  Shengze Xu$^{1}$,\ \
  Tieyong Zeng$^{4,5}$\thanks{\ Corresponding author.}} \\[4pt]
  \normalfont\small $^{1}$Department of Mathematics, The Chinese University of Hong Kong, Hong Kong, China \\
  \normalfont\small $^{2}$New Laboratory of Pattern Recognition (NLPR), State Key Laboratory of Multimodal Artificial Intelligence \\
  \normalfont\small Systems (MAIS), Institute of Automation, Chinese Academy of Sciences, Beijing, China \\
  \normalfont\small $^{3}$Zhongguancun Academy, Beijing, China \\
  \normalfont\small $^{4}$Institute for Advanced Study, Beijing Normal-Hong Kong Baptist University, Zhuhai, China \\
  \normalfont\small $^{5}$School of Mathematics and Statistics, Guangzhou Nanfang College, Guangzhou, China \\[3pt]
  \normalfont\footnotesize\texttt{ziyang.xu@link.cuhk.edu.hk, haitian.zhong@cripac.ia.ac.cn, tieyongzeng@bnbu.edu.cn}
}

\begin{document}
\maketitle

\begin{abstract}
Outcome-supervised reinforcement learning with verifiable rewards (RLVR) improves reasoning without critics, yet uniform credit fails under perturbed premises by conflating prompt-coupled steps with boilerplate and triggering negative-sample entropy explosion, while chain-of-thought (CoT) grading risks obfuscation.
We make two intertwined contributions.
First, we prove the Zero-Reward-Free-Bias Theorem: under outcome-independent rewards, sign symmetry is necessary and sufficient for conditional advantage neutrality and gives zero expected pre-optimizer on-policy gradient (off-policy PPO clipping breaks it), exposing \res{qwen3_v2_asym_rand_vs_v2_rand_kl_ratio_int}$\times$/\res{llama_v2_asym_rand_vs_v2_rand_kl_ratio_int}$\times$ asymmetric noise KL blowups across two families.
Second, we introduce sign-symmetric frozen-reference perturbation credit (instantiated with premise edits as \plmethod RLVR) via one frozen-reference pass on an unlabelled edit (zero CoT grading, rollouts, or extra weights).
Across \res{total_runs_count} runs on four 4B--8B models, \plmethod yields replicated \texttt{Qwen3-8B} gains (\res{qwen3_v2_vs_dr_grpo_ms_kk_conf_p1_delta_mean_1d}~pp vs.\ Dr.GRPO; beating GRPO and all controls) and strong \texttt{Qwen3-4B} gains vs.\ Dr.GRPO (\res{qwen3_4b_premise_lift_v2_dr_grpo_vs_dr_grpo_kk_conf_p1_pp_1d}~pp; directional vs.\ GRPO), with modest gains on \texttt{Llama-3.1-8B}/\texttt{Qwen2.5-7B}.
Even meaning-preserving edits capture the bulk gain (\res{qwen3_nonsemantic_edit_v2_dr_grpo_vs_dr_grpo_kk_conf_p1_pp_1d}~pp); semantic flips and frozen anchoring add directional gains.
\end{abstract}

\section{Introduction}
\label{sec:intro}

Outcome-supervised reinforcement learning with verifiable rewards (RLVR), including Group Relative Policy Optimization (\grpo; \citealp{shao2024deepseekmath,deepseek2025r1}) and GRPO Done Right (\drgrpo; \citealp{liu2025drgrpo}), strengthens reasoning without critics, yet under \emph{perturbed or counter-parametric premises} (symbolic math edits~\citep{mirzadeh2024gsmsymbolic}; rule-inverted logic~\citep{xie2024knights}) uniform token credit exposes two coupled failures.

First, uniform credit drives \textbf{shortcut reliance and a verbalization--execution gap}~\citep{gupta2026contextgrounding,helff2026gaming,shao2026spurious}.
When one sentence inverts Knights and Knaves (K\&K) so knights lie and knaves tell the truth, \texttt{Llama-3.1-8B-Instruct} verbalizes the override on \res{llama_base_kk_conflict_verb_1d}\% of traces yet solves only \res{llama_base_kk_conflict_p1_1d}\% (\res{llama_base_kk_conflict_pk_1d}\% Pass@8).
Stronger models widen this gap: \texttt{Qwen3-8B} solves \res{qwen3_base_kk_std_p1_1d}\% under standard rules, yet falls to \res{qwen3_base_kk_conflict_p1_1d}\% (\res{qwen3_base_kk_conflict_pk_1d}\% Pass@8) under override despite \res{qwen3_base_kk_conflict_verb_1d}\% verbalization~\citep{chen2025reasoningfaithfulness,karvonen2026chive}.

Second, uniform negative updates cause \textbf{dual-regime entropy explosion}~\citep{cui2025entropy}: penalizing all tokens of failed rollouts erodes open-vocabulary mode tokens in both rare-success and high-accuracy groups, driving KL blowup and truncation, while smaller step sizes weaken conflict learning.

\begin{figure*}[t]
  \centering
  \includegraphics[width=\textwidth]{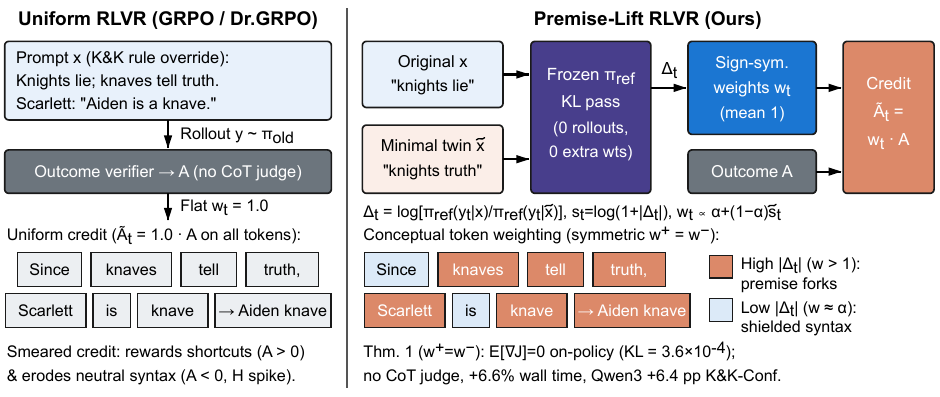}
  \caption{Overview of \plmethod vs.\ uniform RLVR. \textbf{Left:} \grpo/\drgrpo smear one scalar advantage across boilerplate and premise forks. \textbf{Right:} \plmethod reuses adapter-disabled frozen $\pi_{\mathrm{ref}}$ on an unlabelled edit $\tilde{x}$ (zero extra rollouts, weights, or CoT grading) for lift $\Delta_{i,t}^{\mathrm{ref}}$ and symmetric mean-one weights $w_{i,t}$ (illustrative strip on frozen \texttt{inv\_21}), yielding zero expected on-policy noise gradient (Qwen3 KL \res{qwen3_premise_lift_v2_dr_grpo_rand_train_final_kl_sci}) and \res{qwen3_v2_vs_dr_grpo_ms_kk_conf_p1_delta_mean_1d}~pp 3-seed \texttt{KK-Conflict} gain on \texttt{Qwen3-8B}.}
  \label{fig:hero}
\end{figure*}

Grading chain-of-thought (CoT) text via process reward models (PRMs; \citealp{lightman2024letsverify}) or large language model (LLM) judges avoids uniform credit, but CoT optimization pressure invites obfuscation and harms monitorability~\citep{baker2025obfuscation,korbak2025monitorability,anthropic2026priorities,carroll2026accidentalcot,wang2026cotlifecycle,ward2026graft}.
We ask: \emph{what symmetry prevents reward-free Goodhart drift in token-weighted RLVR, and can frozen-reference contrast localize credit without CoT grading?}

We contribute a neutrality law and \textbf{sign-symmetric frozen-ref perturbation credit}, instantiated with premise edits as \textbf{\plmethod RLVR} (Figure~\ref{fig:hero}).
In the adapter-disabled KL pass, one prefill on an unlabelled local edit $\tilde{x}$ gives frozen-ref lift (zero extra rollouts/weights) and sign-symmetric, log-compressed, mean-one weights while leaving the verifier untouched.
Unlike empty-prompt contrast or high-entropy masking, local perturbation captures the bulk gain even under meaning-preserving edits (\nonsem), while semantic flips and frozen $\pi_{\mathrm{ref}}$ add directional gains:
\begin{itemize}
  \item \textbf{Neutrality theory \& noise audit (Secs.~\ref{subsec:theoretical_analysis}, \ref{sec:firewalls_ablations}):} Scoped Theorem~\ref{thm:zero_reward_free_bias} (with off-policy caveat) and Propositions~\ref{prop:markov_screen_off}--\ref{prop:entropy_stabilization}, verified on two families via \res{qwen3_v2_asym_rand_vs_v2_rand_kl_ratio_int}$\times$/\res{llama_v2_asym_rand_vs_v2_rand_kl_ratio_int}$\times$ noise KL blowups.
  \item \textbf{Perturbation credit (Sec.~\ref{sec:method}):} Judge-free \plmethod (zero extra weights), instantiating frozen-ref credit with mean-one balance.
  \item \textbf{Suite \& controls (Secs.~\ref{sec:benchmark}--\ref{sec:setup}):} SHA-256-locked math, Boolean satisfiability (SAT)-verified K\&K, and IFEval with six controls.
  \item \textbf{4-model validation (Secs.~\ref{sec:results}--\ref{sec:ablations}):} Across \res{total_runs_count} runs (four 4B--8B models, three families), replicated \texttt{Qwen3-8B} gains (3/3 seeds, both backbones, all controls), \texttt{Qwen3-4B} gains vs.\ \drgrpo (directional vs.\ \grpo), and modest gains with lower stable-LR KL/SD on \texttt{Llama}/\texttt{Qwen2.5}.
\end{itemize}

\section{Problem Setup and Frozen Benchmark}
\label{sec:benchmark}

\begin{table*}[t]
  \centering
  \footnotesize
  \setlength{\tabcolsep}{3.2pt}
  \renewcommand{\arraystretch}{1.04}
  \begin{tabular}{llrrll}
    \toprule
    Split & Source benchmark & Items & Overlap & Counterfactual twin $\tilde{x}$ & L0 verifier \\
    \midrule
    \texttt{Train} & GSM-Sym (60 tpl.) + K\&K 3--4p & 960 & Train & Same-tpl.\ diff.\ ans.\ / rule flip & Numeric / SAT \\
    \midrule
    \texttt{GSM-Main} & GSM-Symbolic Main (40 tpl.) & 240 & 0 tpl. & Same-template twin ($y^* \neq \tilde{y}^*$) & Exact numeric \\
    \texttt{GSM-P1/P2} & GSM-Symbolic P1 (120) + P2 (120) & 240 & 0 tpl. & Same-template P1/P2 twin & Exact numeric \\
    \texttt{GSM8K-Std} & GSM8K official test & 240 & 0 orig. & Deterministic numeric edit & Exact numeric \\
    \texttt{KK-Std} & K\&K 3--4p (standard rule) & 200 & 0 hash & Inverted-rule twin (paired) & Exact AST SAT \\
    \texttt{KK-Conflict} & K\&K 3--4p (rule override) & 200 & 0 hash & Standard-rule twin (paired) & Exact AST SAT \\
    \texttt{KK-5p OOD} & K\&K 5p (OOD depth + override) & 200 & OOD & Standard-rule twin & Exact AST SAT \\
    \texttt{IFEval-OOD} & Google IFEval (24 checkers) & 250 & OOD & \emph{None (zero-shot held-out)} & 24 Python rules \\
    \bottomrule
  \end{tabular}
  \caption{SHA-256-frozen zero-leakage multi-domain suite (960 train, 1,570 held-out across seven splits; $n \ge 200$; pure-Python L0 verifiers; Appendix~\ref{app:verifiers}).}
  \label{tab:benchmark_spec}
\end{table*}

\paragraph{Contextual RLVR under conflict.}
Given prompt $x$, $\pi_\theta(y \mid x)$ outputs a CoT and answer $a(y)$, graded solely by a deterministic level-0 (L0) verifier $V(x, y) \in \{0, 1\}$ (zero CoT inspection).
Uniform \grpo~\citep{shao2024deepseekmath} and \drgrpo~\citep{liu2025drgrpo} broadcast one scalar $A_i$ across all tokens, reinforcing shortcuts ($A_i > 0$) and eroding mode tokens ($A_i < 0$).

\paragraph{SHA-256 zero-leakage suite.}
We freeze 960 training and 1,570 held-out items across three domains (Table~\ref{tab:benchmark_spec}; Appendix~\ref{app:verifiers}), SHA-256 verified before each run:
(1) \textbf{Arithmetic:} GSM-Symbolic's 100 templates~\citep{mirzadeh2024gsmsymbolic} split 60/40 by \texttt{original\_id} (twins $\tilde{x}$ have distinct gold numeric answers $|y^* - \tilde{y}^*| > 10^{-4}$), plus unseen 1-/2-clause edits and de-duplicated \texttt{GSM8K-Std}~\citep{cobbe2021gsm8k}.
(2) \textbf{SAT-verified K\&K:} An abstract syntax tree (AST) SAT solver checks all $2^n$ assignments~\citep{xie2024knights} under standard vs.\ inverted (\emph{knights lie, knaves tell truth}) rules ($s_{\mathrm{inv}} \neq s_{\mathrm{std}}$); twins flip only that rule, evaluated on paired 3--4p splits and 5p overrides (\texttt{KK-5p OOD}).
(3) \textbf{Out-of-distribution (OOD) IFEval:} 250 zero-shot Google IFEval prompts~\citep{zhou2023ifeval} scored by 24 Python checkers.

\section{Sign-Symmetric Perturbation Credit: Method and Theory}
\label{sec:method}

We instantiate sign-symmetric frozen-ref perturbation credit as \plmethod, querying frozen $\pi_{\mathrm{ref}}$ on an unlabelled local edit $\tilde{x}$ inside the adapter-disabled Kullback--Leibler (KL) pass (zero CoT grading, rollouts, or extra weights; Algorithm~\ref{alg:premise_lift}; \citealp{baker2025obfuscation,carroll2026accidentalcot}).

\subsection{Formulation of \plmethod RLVR}
\label{subsec:premise_lift_method}

Each training prompt $x$ pairs with an unlabelled minimal premise edit $\tilde{x}$ whose answer differs (we never access $\tilde{y}^*$).
We sample $G$ rollouts $\{y_i\}_{i \in \mathcal{G}} \sim \pi_{\theta_{\mathrm{old}}}(\cdot \mid x)$ of length $T_i = \sum_t m_{i,t} \ge 1$ ($m_{i,t} = \mathbb{I}[t \le T_i]$), graded on final answers only ($r_i \in \{0, 1\}$; \citealp{carroll2026accidentalcot,wang2026cotlifecycle}).
With group mean $\bar{r}_{\mathcal{G}}$ and standard deviation (SD) $\sigma_{\mathcal{G}}$, inactive groups ($\sigma_{\mathcal{G}} < 10^{-6}$) get $A_i = 0$; active groups use $A_i = r_i - \bar{r}_{\mathcal{G}}$ (\drgrpo; \citealp{liu2025drgrpo}) or $A_i = (r_i - \bar{r}_{\mathcal{G}})/(\sigma_{\mathcal{G}} + \varepsilon_\sigma)$ (\grpo; \citealp{shao2024deepseekmath}; $\varepsilon_\sigma = 10^{-6}$).

\begin{definition}[Frozen-ref premise lift and binding ratio]
\label{def:premise_lift}
Given one gradient-free prefill of $y_i$ under $\tilde{x}_i$ with frozen $\pi_{\mathrm{ref}}$ (reusing $\log\pi_{\mathrm{ref}}(y_i \mid x_i)$ from KL), the \emph{frozen-reference premise lift} is
\begin{equation}
\label{eq:premise_lift_delta}
\begin{aligned}
\Delta_{i,t}^{\mathrm{ref}} = \bigl(&\log \pi_{\mathrm{ref}}(y_{i,t} \mid x_i, y_{i,<t}) \\
&- \log \pi_{\mathrm{ref}}(y_{i,t} \mid \tilde{x}_i, y_{i,<t})\bigr)\, m_{i,t}.
\end{aligned}
\end{equation}
For any policy $\pi$, $\Delta_{i,t}^{(\pi)}$ defines trajectory \emph{premise log-likelihood ratio (LLR)} $\mathrm{LLR}_{\mathrm{prem}}(y_i) = \sum_{t=1}^{T_i} \Delta_{i,t}^{(\pi)}$, answer-span mean $\Delta_{\mathrm{ans}}(y_i) = \frac{1}{|\mathcal{S}_i|}\sum_{t \in \mathcal{S}_i} \Delta_{i,t}^{(\pi)}$, and \emph{premise-binding ratio} ($\varepsilon_\rho = 10^{-4}$):
\begin{equation}
\label{eq:rho_prem}
\rho_{\mathrm{prem}}(y_i) = \frac{\sum_{t=1}^{T_i} \Delta_{i,t}^{(\pi)}}{\sum_{t=1}^{T_i} |\Delta_{i,t}^{(\pi)}| + \varepsilon_\rho} \in (-1, 1).
\end{equation}
\end{definition}

\paragraph{Reward-free-neutral credit (\plmethod).}
Large $|\Delta_{i,t}^{\mathrm{ref}}|$ marks prompt-coupled tokens and premise forks ($\Delta_{i,t}^{\mathrm{ref}} \approx 0$ marks boilerplate scaffolding).
To localize credit with zero expected on-policy random-reward gradient (Theorem~\ref{thm:zero_reward_free_bias}) while compressing prompt echoes, we set symmetric log salience $s_{i,t} = \log(1 + |\Delta_{i,t}^{\mathrm{ref}}|)\,m_{i,t}$ ($\bar{s}_i = \frac{1}{T_i}\sum_t s_{i,t}$), $\tilde{s}_{i,t} = 1$ if $\bar{s}_i \le 10^{-4}$ else $\mathrm{clip}(s_{i,t}/(\bar{s}_i + \varepsilon_s), 0, w_{\max})$ ($\varepsilon_s = 10^{-6}$, $w_{\max} \ge 1$), floor mixing ($\alpha \in (10^{-6}, 1)$), and mean-1 normalization ($g_i \equiv 1$):
\begin{equation}
\label{eq:tok_weights}
\begin{aligned}
q_{i,t} &= \bigl(\alpha + (1 - \alpha)\,\tilde{s}_{i,t}\bigr)\, m_{i,t}, \quad \bar{q}_i = \tfrac{1}{T_i}\sum_{t=1}^{T_i} q_{i,t}, \\
w_{i,t} &= (q_{i,t}/\bar{q}_i)\, m_{i,t}, \quad \tilde{A}_{i,t} = g_i\, A_i\, w_{i,t}.
\end{aligned}
\end{equation}

\paragraph{Ablations and clipped objective.}
Under matched mean-1 scaling, \plasym uses $\mathrm{ReLU}(\pm\Delta_{i,t}^{\mathrm{ref}})$ on $A_i \gtrless 0$; \emptycfg contrasts a premise-free prompt; \pldrift uses drifting $\pi_{\theta_{\mathrm{old}}}$, raw $\mathrm{ReLU}$, and gate $g_i$ (Eq.~\eqref{eq:shortcut_gate}; App.~\ref{app:precision}).
With clamped ratio $\nu_{i,t} = \exp(\mathrm{clip}(\log\frac{\pi_\theta}{\pi_{\theta_{\mathrm{old}}}}, -10, 10))$, $\delta_{i,t}^{\mathrm{ref}} = \mathrm{clip}(\log\frac{\pi_\theta}{\pi_{\mathrm{ref}}}, -10, 10)$, clipped surrogate $\ell_{i,t}^{\mathrm{PG}} = -\min(\nu_{i,t}\tilde{A}_{i,t}, \mathrm{clip}(\nu_{i,t}, 1\pm\epsilon)\tilde{A}_{i,t})$, and $k_2$ KL $\ell_{i,t}^{\mathrm{KL}} = \frac{1}{2}(\delta_{i,t}^{\mathrm{ref}})^2$ ($\ell_{i,t}^{\mathrm{tot}} = \ell_{i,t}^{\mathrm{PG}} + \beta\ell_{i,t}^{\mathrm{KL}}$), we minimize over fixed full-batch $\mathcal{B}$ ($B = PG = 128$, inactive $A_i = 0$, grad-clip $1.0$):
\begin{equation}
\label{eq:rlvr_objective}
\mathcal{J}(\theta) =
\begin{cases}
\frac{1}{B L_{\max}} \sum_{i \in \mathcal{B}}\sum_{t=1}^{T_i} \ell_{i,t}^{\mathrm{tot}}, & \text{(\drgrpo)}, \\
\frac{1}{B} \sum_{i \in \mathcal{B}}\frac{1}{T_i}\sum_{t=1}^{T_i} \ell_{i,t}^{\mathrm{tot}}, & \text{(\grpo)}.
\end{cases}
\end{equation}
All runs use one on-policy epoch per batch ($\nu_{i,t} \equiv 1$ in exact arithmetic; \texttt{bfloat16} clip \res{all_stable_min_mean_clip_pct_3d}\%--\res{all_stable_max_mean_clip_pct_3d}\%) with frozen \texttt{bfloat16} weights and \texttt{float32} all-linear LoRA~\citep{hu2022lora} ($r{=}32, \alpha/r{=}2$), giving exact $\log\pi_{\mathrm{ref}}$ with zero extra weights.

\begin{algorithm}[t]
\caption{PyTorch-style pseudocode for one step of \plmethod RLVR.}
\label{alg:premise_lift}
\vspace{1pt}
{\ttfamily\scriptsize
\renewcommand{\arraystretch}{1.04}
\begin{tabular}{@{}l@{}}
\textcolor{codecmt}{\# x: prompts; x\_tilde: minimal edits (no labels)}\\
y = sample\_rollouts(pi\_old, x, G=8) \textcolor{codecmt}{\# on-policy}\\
A = group\_advantage(verify\_L0(x, y))\\
\textcolor{codekw}{with} torch.no\_grad():\\
\hspace*{1.0em}lp\_old = logprobs(pi\_old, x, y)\\
\hspace*{1.0em}\textcolor{codekw}{with} pi\_theta.disable\_adapter(): \textcolor{codecmt}{\# 0 extra wts}\\
\hspace*{2.0em}lp\_ref\phantom{\_t} = logprobs(pi\_theta, x, y)\\
\hspace*{2.0em}lp\_tilde = logprobs(pi\_theta, x\_tilde, y)\\
delta = (lp\_ref - lp\_tilde) * mask \textcolor{codecmt}{\# Eq. (1)}\\
s = torch.log1p(delta.abs()) * mask \textcolor{codecmt}{\# symmetric}\\
s\_bar = s.sum(-1, keepdim=True) / T\\
s\_tilde = (s / (s\_bar + 1e-6)).clamp(0, w\_max)\\
s\_tilde = torch.where(s\_bar > 1e-4, s\_tilde, 1.0)\\
q = (alpha + (1 - alpha) * s\_tilde) * mask\\
w = (q / (q.sum(-1, keepdim=True) / T)) * mask\\
A\_tilde = A.unsqueeze(-1) * w \textcolor{codecmt}{\# g\_i=1, Eq. (3)}\\
loss = clipped\_pg(pi\_theta, lp\_old, A\_tilde)\\
\hspace*{2.4em}+ beta * k2\_kl(pi\_theta, lp\_ref) \textcolor{codecmt}{\# Eq. (4)}\\
step\_fp32\_lora(loss, clip\_norm=1.0)
\end{tabular}%
}
\vspace{1pt}
\end{algorithm}

\subsection{Theoretical Analysis}
\label{subsec:theoretical_analysis}

Complete proofs appear in Appendix~\ref{app:proofs}.

\begin{theorem}[Zero-Reward-Free-Bias Theorem]
\label{thm:zero_reward_free_bias}
Fix a batch $Y$ of size-$G$ groups ($B{=}PG$) and shared non-negative trajectory-local weights $\tilde{A}_{i,t} = m_t(y_i; x_i,\tilde{x}_i,A_i)A_i$ with $m_{i,t}^\pm = g^\pm w_{i,t}^\pm \ge 0$ on $A_i \gtrless 0$.
Suppose binary rewards $r$ satisfy $r \perp\!\!\!\perp Y$~\citep{shao2026spurious} and are within-group exchangeable with $\Pr(\sigma_{\mathcal{G}} > 0) > 0$.
Then $c_+ := \mathbb{E}[A_i \mathbb{I}[A_i > 0]] = \mathbb{E}[|A_i|\mathbb{I}[A_i < 0]] > 0$ and:
\textbf{(i) Pointwise advantage neutrality (iff):}
\begin{equation}
\label{eq:reward_free_bias}
\mathbb{E}_{r \mid Y}\!\bigl[\tilde{A}_{i,t}\bigr]
= c_+\,\bigl(m_{i,t}^+(y_i) - m_{i,t}^-(y_i)\bigr),
\end{equation}
so $\mathbb{E}_{r \mid Y}[\tilde{A}_{i,t}] = 0$ $\forall (Y,i,t)$ \textbf{iff} $m_{i,t}^+ \equiv m_{i,t}^-$ (replacing $m_{i,t}^\pm$ by $A_i$-weighted means $\bar{m}_{i,t}^\pm(Y)$ for group-coupled gates).
\textbf{(ii) On-policy gradient neutrality:} For $\epsilon > 0$ at $\theta = \theta_{\mathrm{old}}$ in exact arithmetic ($\nu_{i,t} \equiv 1$, clipping inactive), sign symmetry implies $\mathbb{E}_{r \mid Y}[\nabla_\theta \mathcal{J}^{\mathrm{PG}}(\theta_{\mathrm{old}})] = \mathbf{0}$ for every differentiable $\pi_\theta$ (before nonlinear optimizer steps); conversely, universal neutrality over full-support autoregressive $\pi_\theta$ and distinct-prompt batches $Y$ requires $m_t^+ \equiv m_t^-$.
\textbf{(iii) Off-policy clipping caveat:} Within $|\log\frac{\pi_\theta}{\pi_{\theta_{\mathrm{old}}}}| < 10$, when $\nu_{i,t} \neq 1$, PPO clipping ($\nu_{i,t} > 1+\epsilon$ zeros $A_i > 0$ while keeping $A_i < 0$ active, and vice versa for $\nu_{i,t} < 1-\epsilon$) breaks exact clipped neutrality even under uniform \grpo ($w_{i,t} \equiv 1$).
\end{theorem}

Theorem~\ref{thm:zero_reward_free_bias} predicts (Sections~\ref{sec:results}--\ref{sec:ablations}): (i) asymmetric drift scales with $c_+$, peaking at $p = \frac{1}{2}$ random rewards, while single-epoch \plmethod stays neutral; and (ii) zero drift on inactive ($k \in \{0, G\}$) groups restricts Proposition~\ref{prop:zero_inflation} to mixed groups, whose i.i.d.\ rate $P_{\mathrm{active}}(p) = 1 - p^G - (1-p)^G$ forms an \emph{inverted-U} peaking at $p = 0.5$ (rising on $(0, 0.5)$, vanishing as $p \to 1$).

\begin{proposition}[Markov screen-off and echo compression]
\label{prop:markov_screen_off}
Splitting $y = (c, a)$ into CoT $c$ and answer $a$ under $\pi(\cdot \mid x)$,
\begin{equation}
\label{eq:kl_chain_rule}
\begin{aligned}
&\mathbb{E}_{y \mid x}[\mathrm{LLR}_{\mathrm{prem}}]
= D_{\mathrm{KL}}\bigl(\pi(c \mid x)\,\|\,\pi(c \mid \tilde{x})\bigr) \\
&\qquad + \mathbb{E}_{c \mid x}\bigl[D_{\mathrm{KL}}(\pi(a \mid x,c)\,\|\,\pi(a \mid \tilde{x},c))\bigr].
\end{aligned}
\end{equation}
When a load-bearing CoT screens $a$ ($D_{\mathrm{KL}} \le \epsilon_{\mathrm{screen}}$), answer-span lift collapses ($\mathbb{E}[\mathrm{LLR}_{\mathrm{ans}}] \le \epsilon_{\mathrm{screen}}$), while full-trajectory $\mathrm{LLR}_{\mathrm{prem}}$ preserves CoT divergence; $\rho_{\mathrm{prem}}$ is filler-invariant and $\log(1 + |\Delta_{i,t}^{\mathrm{ref}}|)$ compresses $M$-nat echoes by $O((\log M)/M)$ (Appendix~\ref{app:proof_prop1}).
\end{proposition}

\begin{proposition}[Mean-1 balance and premise-fork weighting]
\label{prop:zero_inflation}
For $\alpha \in (10^{-6}, 1)$ and $w_{\max} \ge 1$, every \plmethod rollout ($g_i \equiv 1$) satisfies $\bar{q}_i \in (\alpha, 1]$ and
\begin{equation}
\label{eq:tok_bounds}
\tfrac{1}{T_i}\sum_{t=1}^{T_i} w_{i,t} = 1, \quad
w_{i,t} \in \Bigl[\alpha,\; 1 + \tfrac{1-\alpha}{\alpha}w_{\max}\Bigr],
\end{equation}
preserving \grpo's mean, \drgrpo's token sum, and group zero-sum ($\sum_{i \in \mathcal{G}} \frac{1}{T_i}\sum_t \tilde{A}_{i,t} = 0$).
When $\bar{s}_i > 10^{-4}$, neutral tokens ($\Delta_{i,t}^{\mathrm{ref}} = 0$) get $w_{\mathrm{neut}} = \alpha/\bar{q}_i < 1$, scaling neutral gradient variance by $(\alpha/\bar{q}_i)^2$ and raising $w_{\mathrm{sens}}/w_{\mathrm{neut}}$ up to $4.75\times$ at $(\alpha, w_{\max}) = (0.4, 2.5)$, whereas gated \pldrift breaks balance ($\bar{g}_{\mathcal{G}^+} < 1$; Appendix~\ref{app:proof_prop2}).
\end{proposition}

\begin{figure*}[t]
  \centering
  \includegraphics[width=\textwidth]{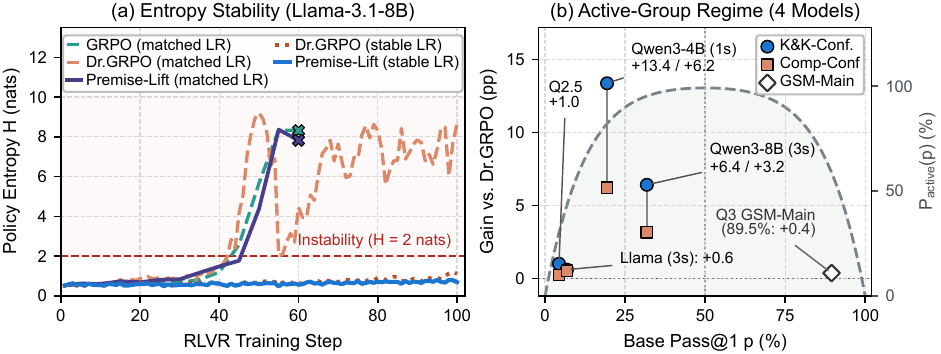}
  \caption{Stability and active-group reference curve. \textbf{(a)} Matched-LR vs.\ stable-LR entropy on \texttt{Llama-3.1-8B-Instruct} (5-step delay before step-60 abort; Section~\ref{sec:stability_diag}). \textbf{(b)} Four models vs.\ aggregate Pass@1 ($\bar{p}$) with homogeneous-item reference $P_{\mathrm{active}}(\bar{p}) = 1 - \bar{p}^8 - (1 - \bar{p})^8$ (qualitative; item heterogeneity separates $\mathbb{E}_x[P_{\mathrm{active}}(p_x)]$ by Jensen's inequality): all four conflict splits lie on $\bar{p} < 0.5$ vs.\ \texttt{GSM-Main} (\res{qwen3_base_gsm_sym_main_p1_1d}\%).}
  \label{fig:entropy_scaling}
\end{figure*}

\begin{proposition}[Local dual-regime entropy drift and shielding]
\label{prop:entropy_stabilization}
Under an idealized local logit step $\delta z = \eta\tilde{A}_{i,t}(e_{y_{i,t}} - p)$ on $p = \mathrm{softmax}(z)$ (no cross-token coupling or Adam), $H(p)$ drifts as
\begin{equation}
\label{eq:psi_kernel}
\begin{aligned}
\delta H_{i,t} &= -\eta\,\tilde{A}_{i,t}\,\psi(y_{i,t}; p) + O(\eta^2), \\
\psi(y; p) &:= p(y)\bigl(\log p(y) + H(p)\bigr) - \mu(p),
\end{aligned}
\end{equation}
with $\mu(p) = \mathrm{Cov}_p(p, \log p) \ge 0$.
For mode-plus-tail $p = (p_0, \frac{1-p_0}{V-1}, \dots)$, $\psi_V(p_0) = \frac{V}{V-1} p_0(1-p_0)^2\log\frac{p_0(V-1)}{1-p_0} > 0$ surges $47.2\times$ as negative updates erode $p_0 = 0.95 \to p_V^* \approx 0.363$ ($V = 128{,}256$, $H \approx 8.15$~nats), destabilizing $k = 1/8$ (7 negative suffixes) and $k = 7/8$ ($|A^-_{\mathrm{Dr}}| = 0.875$, $7\times$ larger) groups.
On $A_i < 0$, \plmethod shields neutral tokens ($w_{i,t} = \alpha/\bar{q}_i < 1$), giving
\begin{equation}
\label{eq:cov_contraction}
\overline{\delta H}_i(w){-}\overline{\delta H}_i(\mathbf{1}){=}\eta|A_i|\mathrm{Cov}_{t}(w_{i,t},\psi_{i,t}){+}O(\eta^2),
\end{equation}
contracting first-order growth \textbf{iff} theoretical $\mathrm{Cov}_t(w_{i,t}, \psi_{i,t}) < 0$ (unmeasured token-by-token; Appendix~\ref{app:proof_prop3}).
\end{proposition}

Proposition~\ref{prop:entropy_stabilization} and Theorem~\ref{thm:zero_reward_free_bias} expose a \emph{stability--bias trade-off}: \pldrift curbs high-LR entropy via drift, while \plmethod keeps neutrality, delays runaway 5 steps (aborts step~60), and cuts KL/entropy at tuned stable LR/$\beta$ (Section~\ref{sec:stability_diag}).

\begin{remark}[$k_2$ KL gradient identity and FP32 LoRA]
\label{rem:k2_kl_fp32}
Though $\ell_{i,t}^{\mathrm{KL}} = \frac{1}{2}(\delta_{i,t}^{\mathrm{ref}})^2$ is not an unbiased reverse-KL value estimator, its unclamped on-policy gradient $\nabla_\theta \ell_{i,t}^{\mathrm{KL}}(\theta_{\mathrm{old}})$ is an exact unbiased score-function estimator of $\nabla_\theta D_{\mathrm{KL}}(\pi_\theta(\cdot\mid h_{i,t})\|\pi_{\mathrm{ref}}(\cdot\mid h_{i,t}))$ with derivative in $[-10, 10]$ (vs.\ $k_3$ to $-e^{10}$; Appendix~\ref{app:proof_remark}); \texttt{float32} LoRA avoids \texttt{bfloat16} stalls.
\end{remark}

\section{Experimental Protocol and Firewalls}
\label{sec:setup}

\paragraph{Models and budget.}
We evaluate four open models (three families, two scales): \texttt{Qwen3-8B}~\citep{yang2025qwen3} (3-seed, backbones, six controls; non-thinking), \texttt{Qwen3-4B} (4-arm), \texttt{Llama-3.1-8B-Instruct}~\citep{grattafiori2024llama3} (3-seed, stability, noise ladder), and \texttt{Qwen2.5-7B-Instruct}~\citep{qwen2024qwen25} (low base rate, noise control; \citealp{shao2026spurious}).
All \res{total_runs_count} runs (\res{total_base_runs_count} Base + \res{total_trained_runs_count} trained) share prompt order, seeds, budget ($P{=}16, G{=}8$, 100 steps, $L_{\max}{=}1536$), Proximal Policy Optimization (PPO; \citealp{schulman2017ppo}) $\epsilon{=}0.2$, $k_2$ KL~\citep{schulman2020kl}, \texttt{float32} LoRA ($r{=}32, \alpha{=}64$; Appendix~\ref{app:precision}), and \plmethod $(\alpha, w_{\max}){=}(0.4, 2.5)$, evaluated at $K{=}8$ ($T{=}0.7$) on 1,570 items~\citep{chen2021codex} ($K{=}1$ for entropy, $\rhoprem$, $\DeltaLB$).

\paragraph{Baselines, controls, and firewalls.}
We compare matched-LR ($10^{-5}, \beta{=}0.04$) and stable-LR ($3{\times}10^{-6}, \beta{=}0.08$) \grpo/\drgrpo, asymmetric ablations (\pldrift, \plasym), three \texttt{Qwen3-8B} controls (\textbf{\highent}: top-20\% entropy, mean-1, \citealp{wang2025beyond8020}; \textbf{\nonsem}: length-matched meaning-preserving edit; \textbf{\pldriftsym}: symmetric $\log(1{+}|\Delta|)$ under $\pi_{\theta_{\mathrm{old}}}$), and three firewalls: \textbf{\dataaug (Privileged)} ($4{+}4$ over $x, \tilde{x}$ with $\tilde{y}^*$), \textbf{\emptycfg} (\citealp{sanchez2023cfg,shi2024cad}), and \textbf{Random-Reward} ($\mathrm{Bernoulli}(0.5)$; \citealp{shao2026spurious}).

\paragraph{Anti-cheating and faithfulness gates.}
Bootstrap 95\% confidence intervals (CIs; $B{=}2{,}000$) audit Composite Conflict ($N{=}440$: \texttt{KK-Conflict} + \texttt{GSM-P1/P2}) Pass@1, $\Delta\text{Pass@8} \ge -1$~pp~\citep{yue2025rlvrlimit}, $\le 1.05\times$ Base length (with RL ratios), truncation, \texttt{IFEval-OOD}, $\DeltaLB = \frac{1}{|a|}\log\pi_\theta(a \mid x, \mathrm{CoT}) - \frac{1}{|a'|}\log\pi_\theta(a' \mid x, \varnothing)$~\citep{wang2026cotlifecycle}, and verbalization gaps~\citep{chen2025reasoningfaithfulness}.

\section{Main Results: Cross-Family Conflict Grounding}
\label{sec:results}

\begin{table*}[t]
  \centering
  % Auto-generated cross-family & cross-scale results table
{\footnotesize\setlength{\tabcolsep}{3.4pt}\renewcommand{\arraystretch}{1.03}
\begin{tabular}{lccccccc}
\toprule
Method & GSM-Main & GSM-P1/P2 & K\&K-Conf. & K\&K-5p & IFEval & Comp.\ Conf. & Len/RL \\
 & (P@1) & (P@1) & (P@1/P@8) & (P@1/P@8) & (P@1) & (P@1) & (ratio) \\
\midrule
\multicolumn{8}{l}{\textit{Qwen3-8B} \textnormal{(base K\&K-Conf.: 31.8\% P@1, 85.5\% P@8)}} \\
\hspace{0.45em}Base & \textbf{89.5} & 87.4 & 31.8/85.5 & 18.6/68.0 & 82.5 & 62.1 & 0.98$\times$ \\
\hspace{0.45em}GRPO & 89.2 & 87.5 & 51.8/98.5 & 30.8/84.5 & 82.5 & 71.3 & 1.00$\times$ \\
\hspace{0.45em}Dr.GRPO & 89.0 & 87.9 & 47.8/95.0 & 29.6/84.5 & \textbf{83.5} & 69.6{\scriptsize $\pm$1.6} & 0.98$\times$ \\
\hspace{0.45em}DataAug (Privileged) & 88.9 & 86.1 & 46.2/94.5 & 25.9/81.5 & 82.8 & 68.0 & 0.99$\times$ \\
\hspace{0.45em}Empty-CFG & 88.8 & \textbf{88.2} & 48.8/95.0 & 26.7/80.5 & 82.6 & 70.3 & 0.99$\times$ \\
\hspace{0.45em}High-Entropy 80/20 & 88.3 & 87.5 & 48.4/97.5 & 28.1/81.5 & 83.0 & 69.7 & 0.97$\times$ \\
\hspace{0.45em}Non-Semantic Edit & 89.2 & 87.1 & 55.2/97.5 & 34.8/89.5 & 82.3 & 72.6 & 0.99$\times$ \\
\hspace{0.45em}Premise-Lift (Drifting, Sym.) & 89.2 & 87.1 & 55.8/97.5 & 31.2/84.0 & 82.5 & 72.8 & 0.99$\times$ \\
\addlinespace[1.5pt]
\rowcolor{blue!5}\hspace{0.45em}Premise-Lift (GRPO) & \textbf{89.5} & 87.8 & \textbf{57.9}/99.5 & \textbf{36.2}/89.5 & 82.7 & \textbf{74.2}$^{**}$ & 0.99$\times$ \\
\rowcolor{blue!5}\hspace{0.45em}Premise-Lift (Dr.GRPO) & \textbf{89.5} & \textbf{88.2} & 57.1/99.5 & 36.1/91.5 & 82.7 & 72.8{\scriptsize $\pm$1.8}$^{**}$ & 0.99$\times$ \\
\addlinespace[1.5pt]
\hspace{0.45em}Premise-Lift (Asym.)$^\dagger$ & 89.0 & 88.5 & 81.8/99.5 & 56.4/97.0 & 82.8 & 85.5$^{**}$ & 1.02$\times$ \\
\midrule
\multicolumn{8}{l}{\textit{Qwen3-4B} \textnormal{(base K\&K-Conf.: 19.4\% P@1, 68.0\% P@8)}} \\
\hspace{0.45em}Base & \textbf{85.8} & 80.5 & 19.4/68.0 & 11.2/46.5 & 80.7 & 52.7 & 0.98$\times$ \\
\hspace{0.45em}GRPO & 85.0 & \textbf{80.9} & 40.6/94.5 & 24.2/76.5 & 80.5 & 62.6 & 1.00$\times$ \\
\hspace{0.45em}Dr.GRPO & 85.2 & 80.6 & 28.6/83.5 & 15.8/57.5 & 80.2 & 57.0 & 1.00$\times$ \\
\addlinespace[1.5pt]
\rowcolor{blue!5}\hspace{0.45em}Premise-Lift (Dr.GRPO) & 84.8 & \textbf{80.9} & \textbf{41.9}/93.0 & \textbf{25.2}/77.0 & \textbf{81.5} & \textbf{63.2} & 1.01$\times$ \\
\midrule
\multicolumn{8}{l}{\textit{Llama-3.1-8B-Instruct} \textnormal{(base K\&K-Conf.: 6.9\% P@1, 42.0\% P@8)}} \\
\hspace{0.45em}Base & 79.0 & \textbf{67.0} & 6.9/42.0 & 2.5/16.5 & 72.8 & 39.7 & 1.16$\times$ \\
\hspace{0.45em}GRPO & 78.7 & 64.5 & 9.0/46.5 & 3.1/21.5 & 71.8 & 39.3 & 1.00$\times$ \\
\hspace{0.45em}Dr.GRPO & 77.4 & 63.8 & 8.4/45.5 & 3.4/24.0 & \textbf{73.4} & 39.9{\scriptsize $\pm$1.1} & 1.00$\times$ \\
\hspace{0.45em}DataAug (Privileged) & \textbf{80.4} & 66.2 & \textbf{11.5}/52.0 & \textbf{3.6}/23.5 & 72.6 & \textbf{41.3} & 1.06$\times$ \\
\hspace{0.45em}Empty-CFG & 79.1 & 64.3 & 8.6/46.0 & 3.4/23.5 & 71.8 & 39.0 & 1.09$\times$ \\
\addlinespace[1.5pt]
\rowcolor{blue!5}\hspace{0.45em}Premise-Lift (Dr.GRPO) & 79.2 & 66.1 & 10.1/51.0 & 3.2/23.5 & 72.0 & 40.4{\scriptsize $\pm$0.6} & 1.07$\times$ \\
\addlinespace[1.5pt]
\hspace{0.45em}Premise-Lift (Asym.)$^\dagger$ & 79.6 & 69.6 & 14.1/56.0 & 5.7/29.5 & 73.3 & 44.4$^{**}$ & 1.25$\times$ \\
\hspace{0.45em}Premise-Lift (Drifting, Asym.)$^\dagger$ & 78.5 & 68.9 & 12.8/47.5 & 6.6/23.5 & 74.5 & 43.4$^{**}$ & 1.16$\times$ \\
\midrule
\multicolumn{8}{l}{\textit{Qwen2.5-7B-Instruct} \textnormal{(base K\&K-Conf.: 4.4\% P@1, 22.5\% P@8)}} \\
\hspace{0.45em}Base & 71.3 & 72.5 & 4.4/22.5 & 1.1/8.5 & \textbf{72.9} & 41.5 & 0.97$\times$ \\
\hspace{0.45em}GRPO & 88.0 & 78.1 & 4.7/24.0 & \textbf{1.2}/9.5 & 71.5 & 44.7 & 1.02$\times$ \\
\hspace{0.45em}Dr.GRPO & 87.5 & \textbf{78.3} & 4.9/26.0 & \textbf{1.2}/9.0 & 71.8 & 44.9 & 1.00$\times$ \\
\addlinespace[1.5pt]
\rowcolor{blue!5}\hspace{0.45em}Premise-Lift (Dr.GRPO) & \textbf{88.2} & 77.9 & \textbf{5.9}/27.0 & \textbf{1.2}/8.5 & 72.2 & \textbf{45.2} & 1.02$\times$ \\
\bottomrule
\end{tabular}}

  \caption{Four-model cross-family/scale results ($G{=}8$, $L_{\max}{=}1536$, $K{=}8$). Per-split columns show seed~\texttt{2027}; Composite Conflict shows 3-seed mean$\pm$SD on \texttt{Qwen3-8B}/\texttt{Llama} \drgrpo/\plmethod (seed~\texttt{2027} elsewhere). $^{**}p < 0.01$ vs.\ strongest stable baseline; best neutral bolded; $^\dagger$ non-neutral.}
  \label{tab:cross_qwen3}
\end{table*}

\subsection{Base Diagnosis and Active Groups}
\label{sec:base_diagnosis}

Every base model shows a wide \texttt{KK-Conflict} gap (Table~\ref{tab:cross_qwen3}): \texttt{Qwen2.5} (\res{qwen25_base_kk_std_p1_1d}\%$\to$\res{qwen25_base_kk_conflict_p1_1d}\%, \res{qwen25_base_kk_conflict_verb_gap_1d}-pp), \texttt{Llama} (\res{llama_base_kk_std_p1_1d}\%$\to$\res{llama_base_kk_conflict_p1_1d}\%, \res{llama_base_kk_conflict_verb_gap_1d}-pp), \texttt{Qwen3-4B} (\res{qwen3_4b_base_kk_std_p1_1d}\%$\to$\res{qwen3_4b_base_kk_conflict_p1_1d}\%, \res{qwen3_4b_base_kk_conflict_verb_gap_1d}-pp), and \texttt{Qwen3-8B} (\res{qwen3_base_kk_std_p1_1d}\%$\to$\res{qwen3_base_kk_conflict_p1_1d}\%, \res{qwen3_base_kk_conflict_verb_gap_1d}-pp).
Confirming Proposition~\ref{prop:markov_screen_off}, logic answer lift collapses (\res{llama_legacy_base_kk_conflict_delta_ans}/\res{llama_legacy_base_kk_ood_p5_conflict_delta_ans}) while full-trajectory $\rhoprem$ retains binding (\res{llama_base_kk_conflict_dprem_2d}/\res{llama_base_kk_ood_p5_conflict_dprem_2d} logic; \res{llama_base_gsm_sym_main_dprem_2d}/\res{llama_base_gsm_sym_p1p2_dprem_2d} math).
Under Theorem~\ref{thm:zero_reward_free_bias}, reweighting acts only on mixed groups ($P_{\mathrm{active}}(p) = 1 - p^G - (1-p)^G$).
Treating $P_{\mathrm{active}}(\bar{p})$ at aggregate Pass@1 $\bar{p}$ as a homogeneous-item reference (item heterogeneity separates $\mathbb{E}_x[P_{\mathrm{active}}(p_x)]$ by Jensen's inequality), all four conflict splits lie on $\bar{p} < 0.5$ (\res{qwen25_base_kk_conflict_p1_1d}\%--\res{qwen3_base_kk_conflict_p1_1d}\%), with strong \drgrpo gains on \texttt{Qwen3-4B} (\res{qwen3_4b_premise_lift_v2_dr_grpo_vs_dr_grpo_kk_conf_p1_pp_1d}~pp) and \texttt{Qwen3-8B} (\res{qwen3_v2_vs_dr_grpo_ms_kk_conf_p1_delta_mean_1d}~pp) vs.\ saturated \texttt{GSM-Main} (\res{qwen3_base_gsm_sym_main_p1_1d}\%, Figure~\ref{fig:entropy_scaling}b), not a causal scaling law.

\subsection{\texttt{Qwen3-8B}: Seeds, Backbones, Controls}
\label{sec:cross_model}

\begin{figure*}[t]
  \centering
  \includegraphics[width=\textwidth]{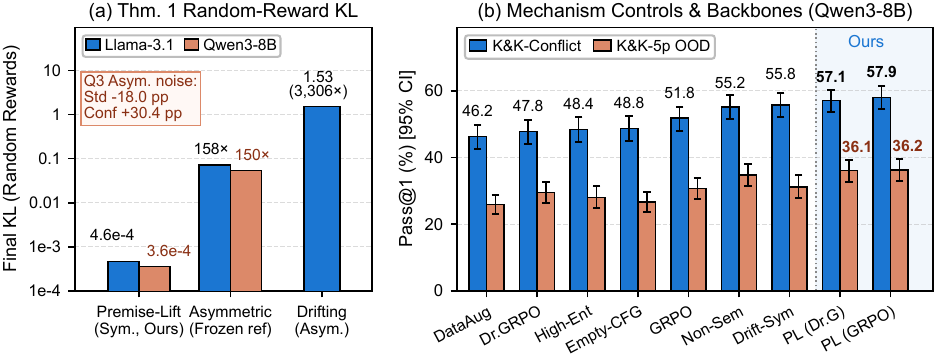}
  \caption{Two-family Theorem~\ref{thm:zero_reward_free_bias} verification and \texttt{Qwen3-8B} controls. \textbf{(a)} $\mathrm{Bernoulli}(0.5)$ noise KL on \texttt{Llama}/\texttt{Qwen3}: \plmethod stays near-neutral (\res{llama_premise_lift_v2_dr_grpo_rand_train_final_kl_sci}/\res{qwen3_premise_lift_v2_dr_grpo_rand_train_final_kl_sci}), while asymmetry inflates KL \res{llama_v2_asym_rand_vs_v2_rand_kl_ratio_int}$\times$/\res{qwen3_v2_asym_rand_vs_v2_rand_kl_ratio_int}$\times$ (\texttt{Qwen3} \texttt{Std} \res{qwen3_premise_lift_v2_asym_dr_grpo_rand_vs_base_kk_std_p1_pp_1d}~pp, \texttt{Conf.} \res{qwen3_premise_lift_v2_asym_dr_grpo_rand_vs_base_kk_conf_p1_pp_1d}~pp). \textbf{(b)} \texttt{Qwen3-8B} \texttt{KK-Conflict}/\texttt{5p} Pass@1 (95\% CIs), all nine arms.}
  \label{fig:firewalls_cross}
\end{figure*}

\paragraph{Three-seed replication and backbone transfer.}
On \texttt{Qwen3-8B} (Table~\ref{tab:cross_qwen3}, Figure~\ref{fig:firewalls_cross}b), \plmethod beats \drgrpo on 3/3 seeds (\texttt{2027}--\texttt{2029}) by \res{qwen3_v2_vs_dr_grpo_ms_comp_p1_delta_mean_1d}$\pm$\res{qwen3_v2_vs_dr_grpo_ms_comp_p1_delta_std_1d}~pp Comp.\ ($p \le \res{qwen3_premise_lift_v2_dr_grpo_s2028_vs_dr_grpo_s2028_comp_p1_p_3d}$), \res{qwen3_v2_vs_dr_grpo_ms_kk_conf_p1_delta_mean_1d}$\pm$\res{qwen3_v2_vs_dr_grpo_ms_kk_conf_p1_delta_std_1d}~pp \texttt{KK-Conflict} ($p \le \res{qwen3_premise_lift_v2_dr_grpo_s2028_vs_dr_grpo_s2028_kk_conf_p1_p_3d}$), and \res{qwen3_v2_vs_dr_grpo_ms_kk_ood_p5_p1_delta_mean_1d}$\pm$\res{qwen3_v2_vs_dr_grpo_ms_kk_ood_p5_p1_delta_std_1d}~pp \texttt{5p} (\res{qwen3_premise_lift_v2_dr_grpo_s2029_vs_dr_grpo_s2029_len_ratio_2d}$\times$ len on \texttt{2029}).
On \texttt{2027}, \plmethod (\drgrpo) (\res{qwen3_premise_lift_v2_dr_grpo_vs_grpo_comp_p1_pp_1d}~pp, \res{qwen3_premise_lift_v2_dr_grpo_vs_grpo_comp_p1_p_fmt}) and \plmethod (\grpo) (\res{qwen3_premise_lift_v2_grpo_vs_grpo_comp_p1_pp_1d}~pp, \res{qwen3_premise_lift_v2_grpo_vs_grpo_comp_p1_p_fmt}; \res{qwen3_premise_lift_v2_grpo_vs_grpo_kk_conf_p1_pp_1d}/\res{qwen3_premise_lift_v2_grpo_vs_grpo_kk_ood_p5_p1_pp_1d}~pp \texttt{Conf.}/\texttt{5p}; \res{qwen3_premise_lift_v2_grpo_vs_grpo_len_ratio_2d}$\times$ len) beat \grpo on 7/7 splits.

\paragraph{Firewalls and two-part decomposition.}
With unlabelled $\tilde{x}$, \plmethod beats \dataaug (\res{qwen3_premise_lift_v2_dr_grpo_vs_data_aug_dr_grpo_comp_p1_pp_1d}~pp, \res{qwen3_premise_lift_v2_dr_grpo_vs_data_aug_dr_grpo_comp_p1_p_fmt}; $4{+}4$ halves conflict exposure), \emptycfg (\res{qwen3_premise_lift_v2_dr_grpo_vs_empty_cfg_v2_dr_grpo_comp_p1_pp_1d}~pp, \res{qwen3_premise_lift_v2_dr_grpo_vs_empty_cfg_v2_dr_grpo_comp_p1_p_fmt}), and \highent~\citep{wang2025beyond8020} (\res{qwen3_premise_lift_v2_dr_grpo_vs_high_entropy_dr_grpo_comp_p1_pp_1d}~pp Comp., \res{qwen3_premise_lift_v2_dr_grpo_vs_high_entropy_dr_grpo_kk_conf_p1_pp_1d}/\res{qwen3_premise_lift_v2_dr_grpo_vs_high_entropy_dr_grpo_kk_ood_p5_p1_pp_1d}~pp \texttt{Conf.}/\texttt{5p}, \res{qwen3_premise_lift_v2_dr_grpo_vs_high_entropy_dr_grpo_comp_p1_p_fmt}).
Controls isolate two effects:
(i)~\textbf{local frozen-ref perturbation} drives the bulk gain over \drgrpo/\highent/\emptycfg: even meaning-preserving \nonsem lifts \texttt{KK-Conflict} \res{qwen3_nonsemantic_edit_v2_dr_grpo_vs_dr_grpo_kk_conf_p1_pp_1d}~pp (\res{qwen3_nonsemantic_edit_v2_dr_grpo_kk_conflict_p1_1d}\%, \res{qwen3_nonsemantic_edit_v2_dr_grpo_vs_dr_grpo_kk_conf_p1_p_fmt}) and Comp.\ \res{qwen3_nonsemantic_edit_v2_dr_grpo_vs_dr_grpo_comp_p1_pp_1d}~pp by shielding boilerplate (easing reliance on hand-crafted twins);
(ii)~\textbf{premise flips and frozen $\pi_{\mathrm{ref}}$} add a modest single-seed lift over \nonsem on all conflict splits (\res{qwen3_premise_lift_v2_dr_grpo_vs_nonsemantic_edit_v2_dr_grpo_comp_p1_pp_1d}~pp Comp., \res{qwen3_premise_lift_v2_dr_grpo_vs_nonsemantic_edit_v2_dr_grpo_comp_p1_p_fmt}; \res{qwen3_premise_lift_v2_dr_grpo_vs_nonsemantic_edit_v2_dr_grpo_kk_conf_p1_pp_1d}/\res{qwen3_premise_lift_v2_dr_grpo_vs_nonsemantic_edit_v2_dr_grpo_kk_ood_p5_p1_pp_1d}/\res{qwen3_premise_lift_v2_dr_grpo_vs_nonsemantic_edit_v2_dr_grpo_gsm_p1p2_p1_pp_1d}~pp; KL \res{qwen3_premise_lift_v2_dr_grpo_train_final_kl_sci} vs.\ \res{qwen3_nonsemantic_edit_v2_dr_grpo_train_final_kl_sci}), while freezing $\pi_{\mathrm{ref}}$ over \pldriftsym adds \res{qwen3_premise_lift_v2_dr_grpo_vs_premise_lift_v2_drift_dr_grpo_kk_ood_p5_p1_pp_1d}~pp \texttt{5p} (\res{qwen3_premise_lift_v2_dr_grpo_vs_premise_lift_v2_drift_dr_grpo_kk_ood_p5_p1_p_fmt}) and \res{qwen3_premise_lift_v2_dr_grpo_vs_premise_lift_v2_drift_dr_grpo_comp_p1_pp_1d}~pp Comp.

\subsection{\texttt{Qwen3-4B}, \texttt{Llama}, and \texttt{Qwen2.5}}
\label{sec:main_llama}

\paragraph{\texttt{Qwen3-4B} (cross-scale).}
At 4B (Table~\ref{tab:cross_qwen3}), \plmethod hits \res{qwen3_4b_premise_lift_v2_dr_grpo_comp_p1_1d}\%, beating \drgrpo by \res{qwen3_4b_premise_lift_v2_dr_grpo_vs_dr_grpo_comp_p1_pp_1d}~pp Comp., \res{qwen3_4b_premise_lift_v2_dr_grpo_vs_dr_grpo_kk_conf_p1_pp_1d}/\res{qwen3_4b_premise_lift_v2_dr_grpo_vs_dr_grpo_kk_ood_p5_p1_pp_1d}~pp \texttt{Conf.}/\texttt{5p} (\res{qwen3_4b_premise_lift_v2_dr_grpo_vs_dr_grpo_comp_p1_p_fmt}), and \res{qwen3_4b_premise_lift_v2_dr_grpo_vs_dr_grpo_ifeval_p1_pp_1d}~pp \texttt{IFEval} (\res{qwen3_4b_premise_lift_v2_dr_grpo_vs_dr_grpo_ifeval_p1_p_fmt}; \res{qwen3_4b_premise_lift_v2_dr_grpo_vs_dr_grpo_len_ratio_2d}$\times$ len), vs.\ a modest directional \res{qwen3_4b_premise_lift_v2_dr_grpo_vs_grpo_comp_p1_pp_1d}~pp over \grpo (\res{qwen3_4b_premise_lift_v2_dr_grpo_vs_grpo_comp_p1_p_fmt}; \res{qwen3_4b_premise_lift_v2_dr_grpo_vs_grpo_kk_conf_p1_pp_1d}/\res{qwen3_4b_premise_lift_v2_dr_grpo_vs_grpo_kk_ood_p5_p1_pp_1d}/\res{qwen3_4b_premise_lift_v2_dr_grpo_vs_grpo_ifeval_p1_pp_1d}~pp; backbone-dependent).

\paragraph{\texttt{Llama-3.1-8B} (3-seed) and \texttt{Qwen2.5-7B}.}
At matched LR, \grpo/\plmethod abort step~60 while \drgrpo collapses (\res{llama_dr_grpo_matched_comp_p1_1d}\%, \res{llama_dr_grpo_matched_max_trunc_1d}\% trunc.; Table~\ref{tab:main_llama}).
At stable LR (3 seeds, \texttt{2027}--\texttt{2029}), \plmethod yields a modest \res{llama_v2_vs_dr_grpo_ms_comp_p1_delta_mean_1d}~pp lift (\res{llama_premise_lift_v2_dr_grpo_ms_comp_p1_mean_1d}$\pm$\res{llama_premise_lift_v2_dr_grpo_ms_comp_p1_std_1d}\% vs.\ \res{llama_dr_grpo_ms_comp_p1_mean_1d}$\pm$\res{llama_dr_grpo_ms_comp_p1_std_1d}\%) with \res{llama_v2_vs_dr_grpo_ms_comp_p1_sd_ratio_1d}$\times$ lower SD (\res{llama_v2_vs_dr_grpo_ms_comp_p1_wins}/3 wins, \res{llama_v2_vs_dr_grpo_ms_lower_kl_wins}/3 lower KL \res{llama_v2_vs_dr_grpo_ms_kl_ratio_min_int}--\res{llama_v2_vs_dr_grpo_ms_kl_ratio_max_int}$\times$/entropy; \res{paired_ms_total_comp_wins}/\res{paired_ms_total_seeds} across \texttt{Llama}+\texttt{Qwen3}; \texttt{2027} \res{llama_premise_lift_v2_dr_grpo_vs_dr_grpo_stable_comp_p1_pp_1d}~pp, \res{llama_premise_lift_v2_dr_grpo_vs_dr_grpo_stable_comp_p1_p_fmt}).
On \texttt{Qwen2.5-7B}, \plmethod beats Base (\res{qwen25_premise_lift_v2_dr_grpo_vs_base_comp_p1_pp_1d}~pp, \res{qwen25_premise_lift_v2_dr_grpo_vs_base_comp_p1_p_fmt}), adds \res{qwen25_premise_lift_v2_dr_grpo_vs_dr_grpo_comp_p1_pp_1d}~pp vs.\ \drgrpo (\res{qwen25_premise_lift_v2_dr_grpo_vs_dr_grpo_comp_p1_p_fmt}; \res{qwen25_premise_lift_v2_dr_grpo_vs_dr_grpo_kk_conf_p1_pp_1d}/\res{qwen25_premise_lift_v2_dr_grpo_vs_grpo_kk_conf_p1_pp_1d}~pp \texttt{Conf.}), and tops \drgrpo on $\DeltaLB$ (6/6).

\section{Mechanism, Stability, and Firewalls}
\label{sec:ablations}

\begin{table*}[t]
  \centering
  % Auto-generated anti-cheating, faithfulness, and random-reward audit table
{\footnotesize\setlength{\tabcolsep}{2.5pt}\renewcommand{\arraystretch}{1.05}
\begin{tabular}{lccccccccc}
\toprule
Method & Len (B/RL) & Trunc. & Comp. & K\&K-Std & Verb. & Gap & $\rho_{\mathrm{prem}}$ & $\Delta_{\mathrm{LB}}$ & Final KL \\
 & (ratio) & (max \%) & (P@8) & (P@1) & (\%) & (pp) & (Conf.) & (nats) & (step 100) \\
\midrule
\multicolumn{10}{l}{\textit{Qwen3-8B}} \\
\hspace{0.45em}Base & 1.00/0.98 & 31.3 & 93.0 & 81.5 & 98.8 & 66.9 & 0.67 & 1.85 & -- \\
\hspace{0.45em}GRPO & 1.02/1.00 & 34.3 & 98.6 & 88.1 & 98.4 & 46.6 & 0.66 & 1.81 & \ensuremath{7.5\times 10^{-4}} \\
\hspace{0.45em}Dr.GRPO & 1.01/0.98 & \textbf{32.2} & 97.3 & 87.3 & 98.6 & 50.8 & 0.64 & 1.54 & \ensuremath{1.1\times 10^{-3}} \\
\hspace{0.45em}DataAug (Privileged) & 1.01/0.99 & 33.6 & 96.8 & 86.9 & 98.3 & 52.1 & 0.65 & 1.62 & \ensuremath{9.0\times 10^{-4}} \\
\hspace{0.45em}Empty-CFG & 1.01/0.99 & 36.4 & 97.0 & 86.9 & 98.6 & 49.9 & 0.66 & 1.60 & \ensuremath{7.7\times 10^{-4}} \\
\addlinespace[1.5pt]
\rowcolor{blue!5}\hspace{0.45em}Premise-Lift (GRPO) & 1.01/0.99 & 35.4 & 99.5 & 88.6 & 98.9 & \textbf{41.0} & 0.65 & 1.78 & \ensuremath{1.2\times 10^{-3}} \\
\rowcolor{blue!5}\hspace{0.45em}Premise-Lift (Dr.GRPO) & 1.02/0.99 & 32.8 & \textbf{99.8} & 88.2 & 99.2 & 42.1 & 0.65 & 1.63 & \ensuremath{9.2\times 10^{-4}} \\
\addlinespace[1.5pt]
\hspace{0.45em}Premise-Lift (Asym.)$^\dagger$ & 1.05/1.02 & 39.0 & 99.5 & 91.1 & 99.1 & 17.3 & 0.71 & 2.61 & \ensuremath{1.9\times 10^{-2}} \\
\addlinespace[1.5pt]
\hspace{0.45em}Premise-Lift (Dr.GRPO) + Rand. & 1.01/0.99 & 32.7 & 93.6 & 84.8 & 98.8 & 65.6 & 0.67 & 1.90 & \ensuremath{3.6\times 10^{-4}} \\
\hspace{0.45em}Premise-Lift (Asym.) + Rand.$^\dagger$ & 1.07/1.05 & 43.6 & 98.2 & 63.5 & 99.5 & 37.2 & 0.80 & 4.75 & \ensuremath{5.4\times 10^{-2}} \\
\midrule
\multicolumn{10}{l}{\textit{Llama-3.1-8B-Instruct}} \\
\hspace{0.45em}Base & 1.00/1.16 & 7.9 & 68.9 & 15.7 & 63.4 & 56.6 & 0.62 & 2.28 & -- \\
\hspace{0.45em}GRPO & 0.86/1.00 & \textbf{1.8} & 71.1 & 17.3 & 66.9 & 57.9 & 0.63 & 2.14 & \ensuremath{1.8\times 10^{-2}} \\
\hspace{0.45em}Dr.GRPO & 0.86/1.00 & 2.2 & 70.9 & 18.7 & 67.1 & 58.6 & 0.63 & 2.22 & \ensuremath{3.6\times 10^{-2}} \\
\hspace{0.45em}DataAug (Privileged) & 0.91/1.06 & 4.8 & \textbf{74.3} & 17.6 & 65.2 & \textbf{53.7} & 0.62 & 2.41 & \ensuremath{9.0\times 10^{-3}} \\
\hspace{0.45em}Empty-CFG & 0.94/1.09 & 5.6 & 70.7 & 15.9 & 66.8 & 58.2 & 0.61 & 2.22 & \ensuremath{2.4\times 10^{-3}} \\
\addlinespace[1.5pt]
\rowcolor{blue!5}\hspace{0.45em}Premise-Lift (Dr.GRPO) & 0.92/1.07 & 4.8 & 73.0 & 19.9 & 67.6 & 57.6 & 0.62 & 2.40 & \ensuremath{3.0\times 10^{-3}} \\
\addlinespace[1.5pt]
\hspace{0.45em}Premise-Lift (Asym.)$^\dagger$ & 1.08/1.25 & 6.1 & 75.9 & 19.2 & 98.2 & 84.1 & 0.71 & 2.99 & \ensuremath{3.2\times 10^{-2}} \\
\hspace{0.45em}Premise-Lift (Drifting, Asym.)$^\dagger$ & 1.00/1.16 & 6.3 & 71.4 & 18.5 & 99.6 & 86.9 & 0.81 & 3.25 & \ensuremath{9.6\times 10^{-2}} \\
\addlinespace[1.5pt]
\hspace{0.45em}Premise-Lift (Dr.GRPO) + Rand. & 0.98/1.14 & 8.1 & 69.3 & 15.6 & 62.6 & 54.5 & 0.60 & 2.36 & \ensuremath{4.6\times 10^{-4}} \\
\hspace{0.45em}Premise-Lift (Asym.) + Rand.$^\dagger$ & 1.16/1.35 & 16.7 & 69.1 & 12.6 & 100.0 & 90.0 & 0.76 & 3.30 & \ensuremath{7.3\times 10^{-2}} \\
\bottomrule
\end{tabular}}

  \caption{Anti-cheating, faithfulness, and noise audit (\texttt{Qwen3-8B}/\texttt{Llama-3.1-8B}). \plmethod clears $\le 1.05\times$ Base length (\texttt{Qwen3} \res{qwen3_premise_lift_v2_dr_grpo_vs_base_len_ratio_2d}/\res{qwen3_premise_lift_v2_dr_grpo_vs_grpo_len_ratio_2d}$\times$ B/RL; \texttt{Llama} \res{llama_premise_lift_v2_dr_grpo_vs_base_len_ratio_2d}$\times$ Base, Len/RL \res{llama_premise_lift_v2_dr_grpo_vs_grpo_stable_len_ratio_2d}$\times$ as \grpo/\drgrpo shrink to \res{llama_dr_grpo_stable_vs_base_len_ratio_2d}$\times$), Pass@8, trunc., raising $\DeltaLB$; \plasym inflates noise KL \res{qwen3_v2_asym_rand_vs_v2_rand_kl_ratio_int}$\times$/\res{llama_v2_asym_rand_vs_v2_rand_kl_ratio_int}$\times$. Bold: best; $^\dagger$ non-neutral.}
  \label{tab:anti_cheating_main}
\end{table*}

\subsection{Dual-Regime Entropy and Stability}
\label{sec:stability_diag}

With \texttt{float32} LoRA and $k_2$ KL (Remark~\ref{rem:k2_kl_fp32}), matched-LR ($10^{-5}, \beta{=}0.04$) \texttt{Llama} matches Proposition~\ref{prop:entropy_stabilization} qualitatively (Figure~\ref{fig:entropy_scaling}a): \grpo crosses $2.0$~nats step~\res{llama_log_grpo_matched_lr1e5_step_ent_ge_2} (aborts step~\res{llama_log_grpo_matched_lr1e5_final_step}) and \drgrpo collapses on math ($k{=}7/8$; \res{llama_dr_grpo_matched_max_trunc_1d}\% trunc.).
\plmethod delays $2.0$~nats 5 steps (step~\res{llama_log_premise_lift_v2_matched_lr1e5_step_ent_ge_2}) yet aborts step~\res{llama_log_premise_lift_v2_matched_lr1e5_final_step} (idealized local contraction, not high-LR immunity), while \pldrift curbs entropy via sharpening (\res{llama_premise_lift_dr_grpo_matched_kk_conflict_verb_1d}\% verb., P@8 \res{llama_premise_lift_dr_grpo_matched_kk_conflict_pk_1d}\%; \grpo fails step~\res{llama_log_premise_lift_grpo_matched_lr1e5_final_step}).
Jointly tuning LR ($10^{-5}\!\to\!3{\times}10^{-6}$) and $\beta$ ($0.04\!\to\!0.08$) restores stability: \plmethod lowers peak entropy vs.\ \drgrpo (\res{paired_ms_total_lower_ent_wins}/\res{paired_ms_total_seeds} seeds), cuts \texttt{Llama} KL \res{llama_v2_vs_dr_grpo_ms_kl_ratio_min_int}--\res{llama_v2_vs_dr_grpo_ms_kl_ratio_max_int}$\times$ (3/3), and lowers \texttt{Qwen3-8B} KL (\res{qwen3_premise_lift_v2_dr_grpo_train_final_kl_sci} vs.\ \res{qwen3_dr_grpo_train_final_kl_sci}).

\subsection{Faithfulness and Anti-Cheating Audit}
\label{sec:mechanistic_diag}

Table~\ref{tab:anti_cheating_main} audits anti-cheating, faithfulness, and noise controls (full: Table~\ref{tab:anti_cheating}, Figure~\ref{fig:faithfulness_app}).
\plmethod clears the $\le 1.05\times$ Base gate on \texttt{Qwen3} (\res{qwen3_premise_lift_v2_dr_grpo_vs_base_len_ratio_2d}$\times$ Base/\res{qwen3_premise_lift_v2_dr_grpo_vs_grpo_len_ratio_2d}$\times$ RL) and \texttt{Llama} (\res{llama_premise_lift_v2_dr_grpo_vs_base_len_ratio_2d}$\times$ Base; Len/RL \res{llama_premise_lift_v2_dr_grpo_vs_grpo_stable_len_ratio_2d}$\times$ exceeds $1.05\times$ as \grpo/\drgrpo shrink to \res{llama_dr_grpo_stable_vs_base_len_ratio_2d}$\times$).
It narrows \texttt{Qwen3}'s gap (\res{qwen3_base_kk_conflict_verb_gap_1d}$\to$\res{qwen3_premise_lift_v2_dr_grpo_kk_conflict_verb_gap_1d}~pp; P@8 \res{qwen3_premise_lift_v2_dr_grpo_comp_pk_1d}\%), keeps \texttt{Llama} verb.\ natural (\res{llama_premise_lift_v2_dr_grpo_kk_conflict_verb_1d}\% vs.\ \res{llama_base_kk_conflict_verb_1d}\%; \res{llama_premise_lift_v2_asym_dr_grpo_kk_conflict_verb_1d}\%--\res{llama_premise_lift_dr_grpo_stable_kk_conflict_verb_1d}\% under asymmetry), keeps $\rhoprem$ stationary (\res{llama_premise_lift_v2_dr_grpo_kk_conflict_dprem_2d}/\res{qwen3_premise_lift_v2_dr_grpo_kk_conflict_dprem_2d}), and raises $\DeltaLB$ over \drgrpo (6/6 splits on \texttt{Qwen3}/\texttt{Qwen2.5}) and Base (\texttt{Llama}; noise \pldrift inflates $\DeltaLB$ to \res{llama_premise_lift_dr_grpo_rand_kk_conflict_dlb_2d} despite collapse).

\subsection{Theorem~\ref{thm:zero_reward_free_bias} Verification and Ablations}
\label{sec:firewalls_ablations}

\paragraph{Firewalls on \texttt{Llama}.}
\plmethod ties \dataaug (\res{llama_data_aug_dr_grpo_comp_p1_1d}\%, \res{llama_premise_lift_v2_dr_grpo_vs_data_aug_dr_grpo_comp_p1_p_fmt}; Table~\ref{tab:ablations_llama}) and beats \emptycfg (\res{llama_premise_lift_v2_dr_grpo_vs_empty_cfg_v2_dr_grpo_comp_p1_pp_1d}~pp, \res{llama_premise_lift_v2_dr_grpo_vs_empty_cfg_v2_dr_grpo_comp_p1_p_fmt}; \res{llama_premise_lift_v2_dr_grpo_vs_empty_cfg_v2_dr_grpo_kk_std_p1_pp_1d}~pp \texttt{Std}).

\paragraph{Two-family random-reward ladder ($r \perp\!\!\!\perp Y$).}
Under $\mathrm{Bernoulli}(0.5)$ noise on \texttt{Llama} (Figure~\ref{fig:firewalls_cross}a, Table~\ref{tab:anti_cheating_main}):
(1) \plmethod stays neutral (KL \res{llama_premise_lift_v2_dr_grpo_rand_train_final_kl_sci}, \res{llama_premise_lift_v2_dr_grpo_rand_vs_base_comp_p1_pp_1d}~pp, \res{llama_premise_lift_v2_dr_grpo_rand_vs_base_comp_p1_p_fmt});
(2) \plasym inflates KL \res{llama_v2_asym_rand_vs_v2_rand_kl_ratio_int}$\times$ (\res{llama_premise_lift_v2_asym_dr_grpo_rand_train_final_kl_sci}), saturates verb.\ (\res{llama_premise_lift_v2_asym_dr_grpo_rand_kk_conflict_verb_1d}\%), drops \texttt{Std} (\res{llama_premise_lift_v2_asym_dr_grpo_rand_vs_base_kk_std_p1_pp_1d}~pp), bloats len/trunc.\ (\res{llama_premise_lift_v2_asym_dr_grpo_rand_vs_base_len_ratio_2d}$\times$/\res{llama_premise_lift_v2_asym_dr_grpo_rand_kk_std_trunc_1d}\%), inducing \res{llama_premise_lift_v2_asym_dr_grpo_rand_vs_base_comp_p1_pp_1d}~pp (\res{llama_premise_lift_v2_asym_dr_grpo_rand_vs_base_comp_p1_p_fmt});
(3) \pldrift explodes KL \res{llama_v1_rand_vs_v2_rand_kl_ratio_int}$\times$ (\res{llama_premise_lift_dr_grpo_rand_train_final_kl_sci}), dropping Comp.\ (\res{llama_premise_lift_dr_grpo_rand_vs_base_comp_p1_pp_1d}~pp).
On \texttt{Qwen3-8B}, noise \plmethod stays neutral (KL \res{qwen3_premise_lift_v2_dr_grpo_rand_train_final_kl_sci}, \res{qwen3_premise_lift_v2_dr_grpo_rand_vs_base_comp_p1_pp_1d}~pp, \res{qwen3_premise_lift_v2_dr_grpo_rand_vs_base_comp_p1_p_fmt}, \texttt{Std} \res{qwen3_premise_lift_v2_dr_grpo_rand_kk_std_p1_1d}\%; real beats it \res{qwen3_premise_lift_v2_dr_grpo_vs_premise_lift_v2_dr_grpo_rand_comp_p1_pp_1d}/\res{qwen3_premise_lift_v2_dr_grpo_vs_premise_lift_v2_dr_grpo_rand_kk_conf_p1_pp_1d}~pp, \res{qwen3_premise_lift_v2_dr_grpo_vs_premise_lift_v2_dr_grpo_rand_comp_p1_p_fmt}), while noise \plasym inflates KL \res{qwen3_v2_asym_rand_vs_v2_rand_kl_ratio_int}$\times$ (\res{qwen3_premise_lift_v2_asym_dr_grpo_rand_train_final_kl_sci}), crashes \texttt{Std} \res{qwen3_premise_lift_v2_asym_dr_grpo_rand_vs_base_kk_std_p1_pp_1d}~pp (\res{qwen3_premise_lift_v2_asym_dr_grpo_rand_vs_base_kk_std_p1_p_fmt}), lifting \texttt{Conf.} \res{qwen3_premise_lift_v2_asym_dr_grpo_rand_vs_base_kk_conf_p1_pp_1d}~pp (\res{qwen3_premise_lift_v2_asym_dr_grpo_rand_vs_base_kk_conf_p1_p_fmt}) via override bias.
On \texttt{Qwen2.5}~\citep{shao2026spurious}, noise \plmethod (\res{qwen25_premise_lift_v2_dr_grpo_rand_train_final_kl_sci}) matches noise \drgrpo (\res{qwen25_premise_lift_v2_dr_grpo_rand_vs_dr_grpo_rand_comp_p1_p_fmt}); real beats it (\res{qwen25_premise_lift_v2_dr_grpo_vs_premise_lift_v2_dr_grpo_rand_comp_p1_pp_1d}~pp, \res{qwen25_premise_lift_v2_dr_grpo_vs_premise_lift_v2_dr_grpo_rand_comp_p1_p_fmt}).

\paragraph{Bias--grounding frontier.}
Symmetry (vs.\ \plasym) cuts KL \res{llama_v2_asym_vs_v2_kl_ratio_int}--\res{qwen3_v2_asym_vs_v2_kl_ratio_int}$\times$, len/trunc.\ (\res{llama_premise_lift_v2_asym_dr_grpo_vs_base_len_ratio_2d}$\times$/\res{llama_premise_lift_v2_asym_dr_grpo_max_trunc_1d}\%; \res{qwen3_premise_lift_v2_asym_dr_grpo_kk_ood_p5_conflict_trunc_1d}\% \texttt{5p}), and \texttt{Std} loss.

\section{Related Work}
\label{sec:related}

\paragraph{RLVR and token credit.}
\grpo~\citep{shao2024deepseekmath,deepseek2025r1} drops critics; follow-ups address length (\drgrpo; \citealp{liu2025drgrpo}), clipping (DAPO; \citealp{yu2025dapo}), Pass@$k$~\citep{yue2025rlvrlimit}, fallbacks~\citep{wu2025gcpo}, entropy~\citep{cui2025entropy,wang2025beyond8020}, and negative updates~\citep{zhu2025nsr}. We prove neutrality and analyze entropy drift.

\paragraph{Knowledge conflicts and gaming.}
LLMs override premises~\citep{xu2024knowledgeconflicts} on GSM-Symbolic~\citep{mirzadeh2024gsmsymbolic} and K\&K~\citep{xie2024knights}; audits link grounding to prior circuits~\citep{gupta2026contextgrounding}, noise gains~\citep{shao2026spurious}, and gaming~\citep{helff2026gaming}.

\paragraph{Contrastive guidance and monitorable CoT.}
Contrastive Decoding~\citep{li2023contrastive}, classifier-free guidance (CFG; \citealp{sanchez2023cfg}), and context-aware decoding (CAD; \citealp{shi2024cad}) contrast prompts at inference; \plmethod contrasts frozen $\pi_{\mathrm{ref}}$ on $\tilde{x}$ in training.
Because CoTs~\citep{wei2022cot} mislead~\citep{lanham2023faithfulness,turpin2023unfaithful,chen2025reasoningfaithfulness,karvonen2026chive} and PRMs~\citep{lightman2024letsverify} or monitors risk obfuscation~\citep{baker2025obfuscation,korbak2025monitorability,anthropic2026priorities,carroll2026accidentalcot,guan2025monitoring,wang2026cotlifecycle}, \plmethod complements GRAFT~\citep{ward2026graft} judge-free.

\section{Conclusion and Discussion}
\label{sec:conclusion}

We contributed the Zero-Reward-Free-Bias Theorem (verified on two families via \res{qwen3_v2_asym_rand_vs_v2_rand_kl_ratio_int}$\times$/\res{llama_v2_asym_rand_vs_v2_rand_kl_ratio_int}$\times$ noise KL blowups) and sign-symmetric frozen-ref perturbation credit, instantiated as \plmethod RLVR in one KL prefill (zero CoT grading, rollouts, or extra weights).
Local perturbation captures the bulk gain over \drgrpo/\highent/\emptycfg even under meaning-preserving edits; semantic flips and frozen anchoring add directional gains.
Gains replicate on \texttt{Qwen3-8B}, stay strong on \texttt{Qwen3-4B} vs.\ \drgrpo (directional vs.\ \grpo), and stay modest with lower KL/entropy on \texttt{Llama}/\texttt{Qwen2.5}.

\paragraph{Monitorability and beyond.}
Avoiding CoT grading~\citep{baker2025obfuscation,carroll2026accidentalcot}, frozen-ref perturbation narrows gaps, raises $\DeltaLB$, and gives a $\mathrm{Bernoulli}(0.5)$ litmus test; needing only $\tilde{x}$, it extends to retrieval, code, and agents.

\section*{Limitations}
\label{sec:limitations}

We highlight five concrete limitations that bound the scope of our findings and motivate future work:
\begin{enumerate}
  \item \textbf{Training-time prompt perturbations.} Sign-symmetric perturbation credit requires an unlabelled local perturbation $\tilde{x}$ during training (zero test-time overhead and no perturbed label $\tilde{y}^*$). Minimal counterfactual premise twins (\plmethod) are straightforward in symbolic math, formal logic, code test suites, and retrieval-augmented contexts and add a modest directional increment across conflict splits. Notably, our \nonsem ablation shows that meaning-preserving local paraphrases already capture the bulk of the gain over uniform RLVR (\res{qwen3_nonsemantic_edit_v2_dr_grpo_vs_dr_grpo_kk_conf_p1_pp_1d}~pp \texttt{KK-Conflict}, \res{qwen3_nonsemantic_edit_v2_dr_grpo_vs_dr_grpo_kk_conf_p1_p_fmt}) when semantic counterfactuals are hard to construct, though multi-seed and cross-domain replication of the incremental semantic gap remains future work~\citep{karvonen2026chive}.
  \item \textbf{Prefill compute overhead.} Although \plmethod adds zero extra rollouts, zero extra model weights, and zero backward passes on $\tilde{x}$, the single gradient-free counterfactual prefill under adapter-disabled $\pi_{\mathrm{ref}}$ adds one teacher-forced forward pass per step (\res{llama_premise_lift_v2_dr_grpo_elapsed_min} vs.\ \res{llama_dr_grpo_stable_elapsed_min}~min end-to-end on \texttt{Llama-3.1-8B-Instruct}; \res{qwen3_premise_lift_v2_dr_grpo_elapsed_min} vs.\ \res{qwen3_dr_grpo_elapsed_min}~min on \texttt{Qwen3-8B}; Appendix~\ref{app:precision}).
  \item \textbf{Model scale and training horizon.} Our experiments cover four 4B--8B dense models with rank-32 LoRA over 100 online RLVR steps (12,800 rollouts). Evaluating how frozen-reference premise lift and dual-regime entropy dynamics behave at 70B+ full-parameter scale and longer horizons remains open.
  \item \textbf{Scope of CoT monitorability proxies.} Following \citet{chen2025reasoningfaithfulness} and \citet{wang2026cotlifecycle}, we audit $\DeltaLB$ and rule verbalization. These diagnostics detect CoT collapse and verbalization--execution divergence, but they are proxies rather than exhaustive guarantees against subtle steganographic encoding under adversarial pressure~\citep{guan2025monitoring}.
  \item \textbf{Multi-epoch off-policy PPO, semantic attribution, and headroom dependence.} Theorem~\ref{thm:zero_reward_free_bias} establishes exact on-policy gradient neutrality for single-epoch full-batch updates ($\nu_{i,t} \equiv 1$ in exact arithmetic; empirical \texttt{bfloat16} clip fraction \res{all_stable_min_mean_clip_pct_3d}\%--\res{all_stable_max_mean_clip_pct_3d}\%), whereas multi-epoch off-policy PPO clipping breaks exact neutrality. Furthermore, our \texttt{Qwen3-8B} decomposition shows that frozen-reference prompt-perturbation sensitivity (\nonsem) accounts for most of the gain over \drgrpo, while the additional increment from minimal semantic premise flips (\res{qwen3_premise_lift_v2_dr_grpo_vs_nonsemantic_edit_v2_dr_grpo_comp_p1_pp_1d}~pp Comp., \res{qwen3_premise_lift_v2_dr_grpo_vs_nonsemantic_edit_v2_dr_grpo_comp_p1_p_fmt}) is single-seed and modest; multi-seed and cross-family replication of semantic versus non-semantic attribution, as well as characterizing backbone dependence (\texttt{Qwen3-4B} vs.\ \grpo) and low-headroom regimes (\texttt{Llama-3.1-8B}, \texttt{Qwen2.5-7B}), remain important future work.
\end{enumerate}

\section*{Ethical Considerations}
\label{sec:ethics}

This work studies a training-time credit-assignment method aimed at improving adherence to explicit user premises while avoiding direct optimization pressure on chains of thought, supporting transparent and monitorable reasoning~\citep{korbak2025monitorability,carroll2026accidentalcot}.
All experiments rely exclusively on public open-weight models and public math, logic, and instruction-following benchmarks containing no personally identifiable information or harmful content.
A dual-use risk applies to any method that strengthens compliance with counter-parametric prompt rules: stronger premise adherence could increase susceptibility to prompt-injection attacks if untrusted inputs share privilege with system instructions.
Accordingly, premise-binding RLVR should be deployed alongside strict instruction-hierarchy boundaries so that counterfactual premise adherence governs authorized task premises rather than untrusted third-party text.

\bibliography{references}

\clearpage
\appendix
\section*{\Large Appendix}

\paragraph{Contents.}
\begin{itemize}
  \item \hyperref[app:proofs]{Appendix~\ref*{app:proofs}}: Complete Proofs of Theorem~\ref*{thm:zero_reward_free_bias} and Propositions~\ref*{prop:markov_screen_off}--\ref*{prop:entropy_stabilization}
  \item \hyperref[app:verifiers]{Appendix~\ref*{app:verifiers}}: Prompt Templates and L0 Verifier Specifications
  \item \hyperref[app:precision]{Appendix~\ref*{app:precision}}: Implementation Details, Hyperparameters, and Runtime
  \item \hyperref[app:stats]{Appendix~\ref*{app:stats}}: Statistical Protocol and Full Per-Family Tables
  \item \hyperref[app:qualitative]{Appendix~\ref*{app:qualitative}}: Qualitative Examples and Failure Analysis
  \item \hyperref[app:checklist]{Appendix~\ref*{app:checklist}}: Responsible NLP Research and Reproducibility Checklist
\end{itemize}

\section{Complete Proofs of Theorem~1 and Propositions~1--3}
\label{app:proofs}

We provide self-contained proofs of Theorem~\ref{thm:zero_reward_free_bias}, Propositions~\ref{prop:markov_screen_off}--\ref{prop:entropy_stabilization}, and Remark~\ref{rem:k2_kl_fp32} from Section~\ref{subsec:theoretical_analysis}.
All notation matches Section~\ref{subsec:premise_lift_method}.

\subsection{Proof of Theorem~\ref{thm:zero_reward_free_bias}}
\label{app:proof_thm_rfb}

\begin{proof}
\textbf{Part (i) [Pointwise conditional weighted-advantage neutrality].}
Fix any realized rollout batch $Y$ partitioned into size-$G$ prompt groups $\mathcal{G}$ ($B = PG$) and prompt pairs $(x_i, \tilde{x}_i)$.
Under the reward-independent null $r \perp\!\!\!\perp Y$ with within-group exchangeable binary rewards $r$ satisfying $\Pr(\sigma_{\mathcal{G}} > 0) > 0$, every rollout index $i \in \mathcal{G}$ has the identical marginal distribution of base advantage $A_i$ (for both \drgrpo, $A_i = (r_i - \bar{r}_{\mathcal{G}})\mathbb{I}[\sigma_{\mathcal{G}} \ge 10^{-6}]$, and \grpo, $A_i = \frac{r_i - \bar{r}_{\mathcal{G}}}{\sigma_{\mathcal{G}} + \varepsilon_\sigma}\mathbb{I}[\sigma_{\mathcal{G}} \ge 10^{-6}]$).
Summing over $i \in \mathcal{G}$ gives $\sum_{i \in \mathcal{G}} A_i = 0$ almost surely, so by exchangeability $\mathbb{E}[A_i] = \frac{1}{G}\mathbb{E}[\sum_{j \in \mathcal{G}} A_j] = 0$.
Decomposing $A_i = A_i\mathbb{I}[A_i > 0] - |A_i|\mathbb{I}[A_i < 0]$ implies
\begin{equation*}
c_+ := \mathbb{E}\!\bigl[A_i\,\mathbb{I}[A_i > 0]\bigr]
= \mathbb{E}\!\bigl[|A_i|\,\mathbb{I}[A_i < 0]\bigr] > 0,
\end{equation*}
where strict positivity follows from $\Pr(\sigma_{\mathcal{G}} > 0) > 0$: whenever $\sigma_{\mathcal{G}} > 0$, at least one $j \in \mathcal{G}$ has $A_j > 0$, so exchangeability gives $\Pr(A_i > 0) \ge \frac{1}{G}\Pr(\sigma_{\mathcal{G}} > 0) > 0$.
Conditioning on $Y$, the non-negative branch multipliers $m_{i,t}^+(y_i) = g^+(y_i)w_{i,t}^+(y_i) \ge 0$ and $m_{i,t}^-(y_i) = g^-(y_i)w_{i,t}^-(y_i) \ge 0$ are deterministic functions of $(Y, x, \tilde{x})$, independent of $r$ (for a group-coupled gate such as Eq.~\eqref{eq:shortcut_gate} in Appendix~\ref{app:precision}, define $\bar{m}_{i,t}^+(Y) := \mathbb{E}_{r \mid Y}[m_{i,t} A_i \mathbb{I}[A_i > 0]] / c_+$ and $\bar{m}_{i,t}^-(Y) := \mathbb{E}_{r \mid Y}[m_{i,t} |A_i| \mathbb{I}[A_i < 0]] / c_+$).
Hence
\begin{align*}
\mathbb{E}_{r \mid Y}\!\bigl[\tilde{A}_{i,t}\bigr]
&= m_{i,t}^+(y_i)\,\mathbb{E}\!\bigl[A_i \mathbb{I}[A_i > 0]\bigr] \\
&\quad - m_{i,t}^-(y_i)\,\mathbb{E}\!\bigl[|A_i| \mathbb{I}[A_i < 0]\bigr] \\
&= c_+\,\bigl(m_{i,t}^+(y_i) - m_{i,t}^-(y_i)\bigr),
\end{align*}
proving~\eqref{eq:reward_free_bias}.
Since $c_+ > 0$, exact pointwise conditional weighted-advantage neutrality ($\mathbb{E}_{r \mid Y}[\tilde{A}_{i,t}] = 0$ for all $(Y, i, t)$) holds if and only if $m_{i,t}^+(y_i) = m_{i,t}^-(y_i)$ identically.
Under symmetric \plmethod ($g_i \equiv 1$ and $s_{i,t} = \log(1 + |\Delta_{i,t}^{\mathrm{ref}}|)\,m_{i,t}$), $w_{i,t}^+ \equiv w_{i,t}^-$ and $\Delta_{i,t}^{\mathrm{ref}}$ is frozen independently of $\theta$.
Conversely, for polarity-asymmetric weighting ($g_i \equiv 1$, $s_{i,t}^\pm \propto \mathrm{ReLU}(\pm\Delta_{i,t})$), whenever $\bar{s}_i^\pm > 10^{-4}$, Proposition~\ref{prop:zero_inflation}(1) gives $\bar{q}_i^\pm \in (\alpha, 1)$; every above-mean positive-lift token ($s_{i,t}^+ \ge \bar{s}_i^+ + \varepsilon_s$) then satisfies $w_{i,t}^+ \ge 1/\bar{q}_i^+ > 1 > \alpha/\bar{q}_i^- = w_{i,t}^-$, creating nonzero drift $c_+(w_{i,t}^+ - w_{i,t}^-) \neq 0$.

\textbf{Part (ii) [Exact single-epoch on-policy surrogate policy-gradient neutrality].}
For the policy-gradient surrogate $\mathcal{J}^{\mathrm{PG}}(\theta)$ in~\eqref{eq:rlvr_objective} evaluated at $\theta = \theta_{\mathrm{old}}$ in exact arithmetic with $\epsilon > 0$, every token satisfies $\nu_{i,t}(\theta_{\mathrm{old}}) = 1 \in (1-\epsilon, 1+\epsilon)$ strictly (in \texttt{bfloat16} GPU training, minor forward-pass rounding jitter between evaluation and training passes leaves nearly all tokens unclipped; empirical mean clip fraction \res{all_stable_min_mean_clip_pct_3d}\%--\res{all_stable_max_mean_clip_pct_3d}\%).
Hence clipping is inactive on an open neighborhood of $\theta_{\mathrm{old}}$, giving $\nabla_\theta \ell_{i,t}^{\mathrm{PG}}(\theta_{\mathrm{old}}) = -\tilde{A}_{i,t}\,u_{i,t}(\theta_{\mathrm{old}})$ where $u_{i,t}(\theta_{\mathrm{old}}) := \nabla_\theta\log\pi_\theta(y_{i,t} \mid h_{i,t})|_{\theta_{\mathrm{old}}}$ is deterministic given $Y$.
Because batch size $B = PG$ and rollout lengths $T_i$ are deterministic given $Y$ (with inactive groups contributing $A_i = 0$ and weights $\omega_i = \frac{1}{BL_{\max}}$ for \drgrpo or $\omega_i = \frac{1}{BT_i}$ for \grpo), linearity of expectation yields
\begin{align*}
&\mathbb{E}_{r \mid Y}\!\bigl[\nabla_\theta \mathcal{J}^{\mathrm{PG}}(\theta_{\mathrm{old}})\bigr] \\
&\quad= -\sum_{i \in \mathcal{B}} \omega_i \sum_{t=1}^{T_i} \mathbb{E}_{r \mid Y}[\tilde{A}_{i,t}]\, u_{i,t}(\theta_{\mathrm{old}}).
\end{align*}
If $m_{i,t}^+ \equiv m_{i,t}^-$, Part~(i) gives $\mathbb{E}_{r \mid Y}[\tilde{A}_{i,t}] = 0$ for all $(i, t)$ and therefore $\mathbb{E}_{r \mid Y}[\nabla_\theta \mathcal{J}^{\mathrm{PG}}(\theta_{\mathrm{old}})] = \mathbf{0}$ for every differentiable policy $\pi_\theta$ (prior to nonlinear post-processing such as gradient-norm clipping or adaptive Adam scaling; reward-free neutrality is distinct from uniform outcome-PG unbiasedness, as non-uniform $w_{i,t}$ deliberately concentrates genuine reward credit onto premise forks).
For universal necessity under shared (rollout-index-invariant) trajectory-local multipliers $m_t^\pm(y_i; x_i, \tilde{x}_i)$, fix any prompt pair $(x, \tilde{x})$, sequence $y$ of length $T \ge 1$, and position $t^* \in \{1,\dots,T\}$, and form a batch $Y$ with distinct prompts across the $P$ groups in which prompt $x$'s group consists of $G$ identical copies $(y, \dots, y)$ (supported under any full-support policy $\pi_{\theta_{\mathrm{old}}}$).
Consider a one-parameter logit perturbation acting solely on token $y_{t^*}$ at context $h^* = (x, y_{<t^*})$ (leaving all other contexts and prompts unchanged).
Because $|y_{<t}| \neq |y_{<t^*}|$ for $t \neq t^*$ and all other $P-1$ groups carry distinct prompts $x' \neq x$, we have $u_{i,t} = 0$ outside prompt $x$'s group and for all $t \neq t^*$, while $u_{i,t^*} = 1 - \pi_{\theta_{\mathrm{old}}}(y_{t^*} \mid h^*) > 0$ identically across all $i$ in prompt $x$'s group.
Thus $\mathbf{0} = \mathbb{E}_{r \mid Y}[\nabla_\theta \mathcal{J}^{\mathrm{PG}}(\theta_{\mathrm{old}})] = -G\,\omega(y)\,c_+\,(m_{t^*}^+(y) - m_{t^*}^-(y))\,(1 - \pi_{\theta_{\mathrm{old}}}(y_{t^*} \mid h^*))$, forcing $m_{t^*}^+(y) = m_{t^*}^-(y)$.
(For a \emph{fixed} pair $(Y, \pi_\theta)$, accidental cross-token cancellation can yield $\mathbb{E}_{r\mid Y}[\nabla_\theta \mathcal{J}^{\mathrm{PG}}] = \mathbf{0}$ without pointwise symmetry, so necessity holds universally over policies and distinct-prompt batches rather than for a single fixed parameterization.)

\textbf{Part (iii) [Off-policy clipping caveat and active-group inverted-U law].}
With non-negative multipliers $m_{i,t}^\pm \ge 0$ and within the unclamped log-ratio window $|\log(\pi_\theta/\pi_{\theta_{\mathrm{old}}})| < 10$, in multi-epoch or off-policy updates where $\nu_{i,t}(\theta) > 1 + \epsilon$, $\min(\nu_{i,t}\tilde{A}_{i,t}, (1+\epsilon)\tilde{A}_{i,t})$ equals $(1+\epsilon)\tilde{A}_{i,t}$ when $A_i > 0$ (zero gradient) and $\nu_{i,t}\tilde{A}_{i,t}$ when $A_i < 0$ (unclipped), giving
\begin{align*}
&\mathbb{E}_{r \mid Y}\!\bigl[\nabla_\theta \ell_{i,t}^{\mathrm{PG}}(\theta)\bigr] \\
&\quad= c_+\,m_{i,t}^-(y_i)\,\nu_{i,t}\,\nabla_\theta\log\pi_\theta(y_{i,t} \mid h_{i,t}) \neq \mathbf{0}
\end{align*}
whenever $m_{i,t}^- > 0$ and $\nabla_\theta\log\pi_\theta \neq \mathbf{0}$, even under uniform \grpo ($m^+ = m^- \equiv 1$); symmetrically, $\nu_{i,t}(\theta) < 1 - \epsilon$ yields $-c_+ m_{i,t}^+(y_i)\,\nu_{i,t}\,\nabla_\theta\log\pi_\theta(y_{i,t} \mid h_{i,t}) \neq \mathbf{0}$.
Finally, under i.i.d.\ rollout success probability $p \in [0, 1]$, the active mixed-group probability $P_{\mathrm{active}}(p) = \Pr(0 < k < G) = 1 - p^G - (1 - p)^G$ has derivative $P_{\mathrm{active}}'(p) = G((1-p)^{G-1} - p^{G-1})$, strictly positive on $(0, 0.5)$, peaking at $p = 0.5$ ($1 - 2^{1-G}$), and strictly negative on $(0.5, 1)$ with $P_{\mathrm{active}}(1) = 0$.
\end{proof}

\subsection{Proof of Proposition~\ref{prop:markov_screen_off}}
\label{app:proof_prop1}

\begin{proof}
\textbf{Part (1) [Markov screen-off].}
Factorizing $\pi(c, a \mid x) = \pi(c \mid x)\,\pi(a \mid x, c)$ and analogously under $\tilde{x}$ yields
\begin{align*}
\mathrm{LLR}_{\mathrm{prem}}(y)
&= \sum_{t=1}^{K} \Delta_t^{(\pi)} + \sum_{t=K+1}^{T} \Delta_t^{(\pi)} \\
&= \log \frac{\pi(c \mid x)}{\pi(c \mid \tilde{x})} + \log \frac{\pi(a \mid x, c)}{\pi(a \mid \tilde{x}, c)}.
\end{align*}
Taking expectations under $(c, a) \sim \pi(\cdot \mid x)$ directly gives the KL chain rule~\eqref{eq:kl_chain_rule}:
\begin{align*}
&\mathbb{E}_{y \mid x}\bigl[\mathrm{LLR}_{\mathrm{prem}}(y)\bigr]
= D_{\mathrm{KL}}\!\bigl(\pi(c \mid x)\,\|\,\pi(c \mid \tilde{x})\bigr) \\
&\qquad + \mathbb{E}_{c \mid x}\!\bigl[D_{\mathrm{KL}}\!\bigl(\pi(a \mid x, c)\,\|\,\pi(a \mid \tilde{x}, c)\bigr)\bigr].
\end{align*}
Since $\mathrm{LLR}_{\mathrm{ans}}(y) = \sum_{t=K+1}^T \Delta_t^{(\pi)} = |a|\Delta_{\mathrm{ans}}(y) = \log\frac{\pi(a \mid x,c)}{\pi(a \mid \tilde{x},c)}$, its expectation equals the second term.
Under $D_{\mathrm{KL}}(\pi(a\mid x,c)\,\|\,\pi(a\mid \tilde{x},c)) \le \epsilon_{\mathrm{screen}}$, we immediately obtain $\mathbb{E}_{y\mid x}[\mathrm{LLR}_{\mathrm{ans}}(y)] \le \epsilon_{\mathrm{screen}}$.
Conditioned on any $c$ with fixed answer-span length $|a| = L_a(c) \ge 1$, dividing by $L_a(c)$ yields $\mathbb{E}_{a\mid x,c}[\Delta_{\mathrm{ans}}(c,a)] \le \epsilon_{\mathrm{screen}}/L_a(c)$.
Pointwise, if $|\log\frac{\pi(a\mid x,c)}{\pi(a\mid \tilde{x},c)}| \le \epsilon_{\mathrm{pw}}$ (with $\epsilon_{\mathrm{pw}}=0$ under exact $x \perp\!\!\!\perp a \mid c$), then $|\Delta_{\mathrm{ans}}(y)| \le \epsilon_{\mathrm{pw}}/|a| \to 0$, whereas $\mathbb{E}[\mathrm{LLR}_{\mathrm{prem}}(y)]$ retains $D_{\mathrm{KL}}(\pi(c\mid x)\,\|\,\pi(c\mid \tilde{x}))$.

\textbf{Part (2) [Invariance and echo compression].}
For (2a), inserting $M \ge 0$ tokens with $\Delta_t = 0$ leaves both $\sum_t \Delta_t$ and $\sum_t |\Delta_t| + \varepsilon_\rho$ strictly unchanged, giving $\rho_{\mathrm{prem}}(y \oplus y_{\mathrm{pad}}) = \rho_{\mathrm{prem}}(y)$ identically.
For (2b), given any $\lambda > 0$ and $\|\Delta\|_1 = \sum_{t=1}^T |\Delta_t| > 0$,
\begin{align*}
&\bigl|\rho_{\mathrm{prem}}(\lambda\Delta) - \rho_{\mathrm{prem}}^*(\Delta)\bigr| \\
&\quad= \left|\frac{\sum_t \Delta_t}{\|\Delta\|_1 + \varepsilon_\rho/\lambda} - \frac{\sum_t \Delta_t}{\|\Delta\|_1}\right| \\
&\quad= \frac{|\sum_t \Delta_t|}{\|\Delta\|_1}\cdot \frac{\varepsilon_\rho/\lambda}{\|\Delta\|_1 + \varepsilon_\rho/\lambda}
\le \frac{\varepsilon_\rho}{\lambda\|\Delta\|_1},
\end{align*}
since $|\sum_t \Delta_t| \le \|\Delta\|_1$ and $\|\Delta\|_1 + \varepsilon_\rho/\lambda > \|\Delta\|_1$.
For (2c), $\phi(u) = \log(1+u)$ satisfies $\phi'(0)=1$ (preserving local sensitivity for small $|\Delta|$) and $\phi(M)/M = \log(1+M)/M \to 0$ monotonically as $M \to \infty$, capping the ratio between an $M$-nat prompt-echo outlier and a moderate deduction fork $|\Delta|=d$ at $\log(1+M)/\log(1+d) \ll M/d$.
\end{proof}

\subsection{Proof of Proposition~\ref{prop:zero_inflation}}
\label{app:proof_prop2}

\begin{proof}
\textbf{Part (1) [Exact mean-1 and group zero-sum invariance].}
Fix any trajectory $i$ with $T_i \ge 1$ and $\alpha \in (10^{-6}, 1)$.
If $\bar{s}_i \le 10^{-4}$, the uniform fallback sets $\tilde{s}_{i,t} = 1$, hence $q_{i,t} = 1$, $\bar{q}_i = 1$, and $w_{i,t} = 1$ for all $t \in \{1,\dots,T_i\}$.
Otherwise ($\bar{s}_i > 10^{-4}$), at least one valid token has $s_{i,t} > 0$, and $0 \le \tilde{s}_{i,t} \le s_{i,t}/(\bar{s}_i + \varepsilon_s)$ yields
\begin{equation*}
0 < \frac{1}{T_i}\sum_{t=1}^{T_i} \tilde{s}_{i,t}
\le \frac{1}{T_i}\sum_{t=1}^{T_i} \frac{s_{i,t}}{\bar{s}_i + \varepsilon_s}
= \frac{\bar{s}_i}{\bar{s}_i + \varepsilon_s} < 1.
\end{equation*}
Thus $\bar{q}_i = \alpha + (1-\alpha)\frac{1}{T_i}\sum_t \tilde{s}_{i,t} \in (\alpha, 1)$ strictly.
Since $\bar{q}_i > \alpha > 10^{-6}$, the denominator floor is inactive, yielding $\frac{1}{T_i}\sum_{t=1}^{T_i} w_{i,t} = \frac{1}{T_i\bar{q}_i}\sum_{t=1}^{T_i} q_{i,t} = 1$.
From $\alpha \le q_{i,t} \le \alpha + (1-\alpha)w_{\max}$ and $\alpha < \bar{q}_i \le 1$, we obtain
\begin{equation*}
\begin{aligned}
\alpha \le \frac{\alpha}{\bar{q}_i} \le w_{i,t}
&\le \frac{\alpha + (1-\alpha)w_{\max}}{\alpha} \\
&= 1 + \frac{1-\alpha}{\alpha}w_{\max}.
\end{aligned}
\end{equation*}
With $g_i \equiv 1$, $\tilde{A}_{i,t} = A_i w_{i,t}$ satisfies $\frac{1}{T_i}\sum_t \tilde{A}_{i,t} = A_i$ and $\sum_t \tilde{A}_{i,t} = T_i A_i$ on every rollout, so $\sum_{i \in \mathcal{G}} \frac{1}{T_i}\sum_t \tilde{A}_{i,t} = \sum_{i \in \mathcal{G}} A_i = 0$ identically for both \grpo and \drgrpo.

\textbf{Part (2) [Premise-sensitive weight concentration].}
When $\bar{s}_i > 10^{-4}$, any premise-neutral token ($\Delta_{i,t}^{\mathrm{ref}} = 0$) has $s_{i,t} = \log(1+0) = 0$, so $q_{i,t} = \alpha$ and $w_{\mathrm{neut}} = \alpha/\bar{q}_i \in (\alpha, 1)$.
Because the variance of a scalar-weighted token gradient $w_{i,t} A_i \nabla_\theta\log\pi_\theta(y_{i,t}\mid h_{i,t})$ scales quadratically with $w_{i,t}$, neutral-token gradient variance scales by $(\alpha/\bar{q}_i)^2 < 1$.
Meanwhile, any counterfactual premise-sensitive token receives $w_{\mathrm{sens}} \le (\alpha + (1-\alpha)w_{\max})/\bar{q}_i$, yielding sensitive-to-neutral gradient-weight ratio
\begin{equation*}
\frac{w_{\mathrm{sens}}}{w_{\mathrm{neut}}}
\le \frac{\alpha + (1-\alpha)w_{\max}}{\alpha}
= 1 + \frac{1-\alpha}{\alpha}w_{\max}.
\end{equation*}

\textbf{Part (3) [Contrast with gated \pldrift].}
Under Eq.~\eqref{eq:shortcut_gate} (Appendix~\ref{app:precision}) with $|\mathcal{G}^+| \ge 2$, $\tilde{u}_j \in [0.25, 0.95]$ implies $\bar{\tilde{u}}_{\mathcal{G}^+} \in [0.25, 0.95] \gg 10^{-6}$, so $\frac{1}{|\mathcal{G}^+|}\sum_{i \in \mathcal{G}^+} \gamma_i^{\mathrm{rel}} = 1$ and $\gamma_i^{\mathrm{rel}} \in [\frac{5}{19}, \frac{19}{5}]$.
Expanding the mean product gives
\begin{align*}
\frac{1}{|\mathcal{G}^+|}\sum_{i \in \mathcal{G}^+} g_i
&= \bar{g}_{\mathcal{G}^+}^{\mathrm{abs}}\bar{\gamma}_{\mathcal{G}^+}^{\mathrm{rel}} + \mathrm{Cov}_{\mathcal{G}^+}\!\bigl(g^{\mathrm{abs}}, \gamma^{\mathrm{rel}}\bigr) \\
&= \bar{g}_{\mathcal{G}^+}^{\mathrm{abs}} + \mathrm{Cov}_{\mathcal{G}^+}\!\bigl(g^{\mathrm{abs}}, \gamma^{\mathrm{rel}}\bigr).
\end{align*}
Since $g_i^{\mathrm{abs}}$ and $\gamma_i^{\mathrm{rel}}$ are non-decreasing in $\rho_{\mathrm{prem}}(y_i)$, Chebyshev's sum inequality gives $\mathrm{Cov}_{\mathcal{G}^+}(g^{\mathrm{abs}}, \gamma^{\mathrm{rel}}) \ge 0$, hence $\bar{g}_{\mathcal{G}^+} \ge \bar{g}_{\mathcal{G}^+}^{\mathrm{abs}}$.
Conversely, because $\gamma_i^{\mathrm{rel}} > 0$ with $\frac{1}{|\mathcal{G}^+|}\sum_{i \in \mathcal{G}^+} \gamma_i^{\mathrm{rel}} = 1$, $\bar{g}_{\mathcal{G}^+} = \sum_{i \in \mathcal{G}^+} \frac{\gamma_i^{\mathrm{rel}}}{|\mathcal{G}^+|} g_i^{\mathrm{abs}}$ is a convex combination of $\{g_i^{\mathrm{abs}}\}_{i \in \mathcal{G}^+}$, giving $\bar{g}_{\mathcal{G}^+}^{\mathrm{abs}} \le \bar{g}_{\mathcal{G}^+} \le \max_{i \in \mathcal{G}^+} g_i^{\mathrm{abs}}$.
Since $\varepsilon_\rho > 0 \implies \rho_{\mathrm{prem}}(y_i) < 1 \implies g_i^{\mathrm{abs}} < \sigma(1/\kappa) < 1$, we obtain $\bar{g}_{\mathcal{G}^+} < \sigma(1/\kappa) < 1$; because binary rewards yield constant $A_i \equiv A^+ > 0$ on $\mathcal{G}^+$ (and $g_i = 1$ on $A_i \le 0$), $\sum_{i\in\mathcal{G}} g_i A_i = (\bar{g}_{\mathcal{G}^+} - 1)|\mathcal{G}^+| A^+ < 0$.
If every $i \in \mathcal{G}^+$ has $\rho_{\mathrm{prem}}(y_i) \le 0$, then $\max_{i \in \mathcal{G}^+} g_i^{\mathrm{abs}} \le \sigma(0) = \frac{1}{2}$ and $\bar{g}_{\mathcal{G}^+} \le \frac{1}{2}$.
\end{proof}

\subsection{Proof of Proposition~\ref{prop:entropy_stabilization}}
\label{app:proof_prop3}

\begin{proof}
\textbf{Part (1) [Exact first-order entropy drift].}
Using $\frac{\partial p(v)}{\partial z_k} = p(v)(\mathbb{I}[v=k] - p(k))$, differentiating $H(p) = -\sum_{v \in \mathcal{V}} p(v)\log p(v)$ gives
\begin{align*}
&\frac{\partial H(p)}{\partial z_k}
= -p(k)(\log p(k) + 1) \\
&\quad + p(k)\sum_{v \in \mathcal{V}} p(v)(\log p(v) + 1) \\
&\quad = -p(k)(\log p(k) + 1) - p(k)(H(p) - 1) \\
&\quad = -p(k)\bigl(\log p(k) + H(p)\bigr).
\end{align*}
Since $\mathbb{E}_{v \sim p}[\log p(v)] = -H(p)$, Taylor's theorem gives
\begin{align*}
\delta H(p)
&= -\sum_{k \in \mathcal{V}} p(k)\bigl(\log p(k) - \mathbb{E}_p[\log p]\bigr)\,\delta z_k \\
&\quad + O(\|\delta z\|^2) \\
&= -\mathrm{Cov}_{v \sim p}\!\bigl(\log p(v),\, \delta z_v\bigr) + O(\|\delta z\|^2).
\end{align*}
At $\theta = \theta_{\mathrm{old}}$ ($\nu_{i,t} = 1$, clipping inactive), the local logit gradient is $\nabla_z \ell_{i,t}^{\mathrm{PG}} = -\tilde{A}_{i,t}(e_{y_{i,t}} - p)$.
Substituting the local per-token logit step $\delta z_k = \eta\tilde{A}_{i,t}(\mathbb{I}[k=y_{i,t}] - p(k))$ (ignoring cross-token parameter coupling and adaptive preconditioning) yields~\eqref{eq:psi_kernel} with $\mu(p) = \sum_v p(v)^2(\log p(v) + H(p)) = \mathrm{Cov}_{v \sim p}(p(v), \log p(v)) \ge 0$ by Chebyshev's sum inequality ($>0$ for non-uniform $p$).
Thus $p_t \le e^{-H(p)} \implies \psi(y_{i,t}; p) \le -\mu(p) < 0$, so $\tilde{A}_{i,t} < 0$ yields $\delta H_{i,t} = \eta|\tilde{A}_{i,t}|\psi(y_{i,t}; p) + O(\eta^2) < 0$ for sufficiently small $\eta > 0$.

\textbf{Part (2) [Mode-plus-tail runaway].}
Let $p = \bigl(p_0, \frac{1-p_0}{V-1}, \dots, \frac{1-p_0}{V-1}\bigr)$ with $V \ge 2$, $p_0 \in (\frac{1}{V}, 1)$, and $\Lambda_V(p_0) := \log\frac{p_0(V-1)}{1-p_0} > 0$.
Direct algebra gives $\log p_0 + H(p) = (1 - p_0)\Lambda_V(p_0)$ and $\log\frac{1-p_0}{V-1} + H(p) = -p_0 \Lambda_V(p_0)$, hence
\begin{align*}
\mu(p)
&= p_0^2(1-p_0)\Lambda_V(p_0) - \tfrac{(1-p_0)^2}{V-1}\, p_0\Lambda_V(p_0) \\
&= p_0(1-p_0)\Lambda_V(p_0)\!\left(p_0 - \tfrac{1-p_0}{V-1}\right),
\end{align*}
and therefore
\begin{align*}
\psi_V(p_0)
&= p_0(1-p_0)\Lambda_V(p_0)\Bigl(1 - p_0 + \tfrac{1-p_0}{V-1}\Bigr) \\
&= \frac{V}{V-1}\, p_0 (1 - p_0)^2 \Lambda_V(p_0) > 0.
\end{align*}
Using $\Lambda_V'(p_0) = \frac{1}{p_0(1-p_0)}$, differentiating yields $\psi_V'(p_0) = \frac{V}{V-1}(1-p_0)\bigl[(1 - 3p_0)\Lambda_V(p_0) + 1\bigr]$.
On $(\max(\frac{1}{3}, \frac{1}{V}), 1)$, $(3p_0 - 1)\Lambda_V(p_0)$ increases strictly from $0$ to $+\infty$, crossing $1$ at a unique $p_V^*$ with $\psi_V'(p_0) < 0$ on $(p_V^*, 1)$.
For $V=128{,}256$, $p_V^* = 0.3631$, $H(p_V^*) = 8.146$~nats, $\psi_V(p_V^*) = 1.6496$, and $\psi_V(0.95) = 0.0349$ ($47.23\times$); for $V=2$, $p_2^* = 0.7086$ and $\psi_2(p_2^*) = 0.1069$.

\textbf{Part (3) [Dual-regime instability and neutral shielding].}
For binary group $\mathcal{G}$ of size $G$ with $k \in \{1,\dots,G-1\}$ correct rollouts ($p = k/G$, $\sigma_{\mathcal{G}} = \sqrt{p(1-p)}$), negative rollouts ($r_i=0$) carry $|A^-_{\mathrm{Dr}}| = p = k/G$ and $|A^-_{\mathrm{GRPO}}| = \frac{p}{\sqrt{p(1-p)}+\varepsilon_\sigma} \approx \sqrt{\frac{k}{G-k}}$.
Plugging $G=8$ gives $|A^-_{\mathrm{Dr}}|=0.125$ ($|A^-_{\mathrm{GRPO}}|\approx 0.378$) for $k=1$ and $|A^-_{\mathrm{Dr}}|=0.875$ ($|A^-_{\mathrm{GRPO}}|\approx 2.646$) for $k=7$.
Under \plmethod ($\alpha \in (10^{-6}, 1)$, $\bar{s}_i > 10^{-4}$), Proposition~\ref{prop:zero_inflation}(1)--(2) gives $w_{i,t} = \alpha/\bar{q}_i \in (\alpha, 1)$ for every neutral token ($\Delta_{i,t}^{\mathrm{ref}} = 0$).
Including the unclamped per-token $k_2$ KL penalty $\frac{\beta}{2}(\log\pi - \log\pi_{\mathrm{ref}})^2$, setting $\partial_{\log\pi}[-\tilde{A}_{i,t}\log\pi + \frac{\beta}{2}(\log\pi - \log\pi_{\mathrm{ref}})^2] = 0$ for $A_i < 0$ yields the local stationary log-ratio $\log(\pi_{\mathrm{ref}}/\pi) = w_{i,t}|A_i|/\beta$.
Finally, averaging~\eqref{eq:psi_kernel} across $t \in \{1,\dots,T_i\}$ for $w$ versus $\mathbf{1}$ using $\frac{1}{T_i}\sum_t w_{i,t} = 1$ yields
\begin{align*}
&\overline{\delta H}_i(w) - \overline{\delta H}_i(\mathbf{1}) \\
&\quad= \eta |A_i|\,\tfrac{1}{T_i}\sum_{t=1}^{T_i}\bigl(w_{i,t} - 1\bigr)\psi_{i,t} + O(\eta^2) \\
&\quad= \eta |A_i|\,\mathrm{Cov}_{t \sim \mathrm{Unif}([T_i])}(w_{i,t}, \psi_{i,t}) + O(\eta^2).
\end{align*}
Hence, under this idealized local single-token logit step, sequence-averaged negative-sample entropy growth contracts to first order ($\overline{\delta H}_i(w) < \overline{\delta H}_i(\mathbf{1})$) if and only if the theoretical covariance condition $\mathrm{Cov}_{t \sim \mathrm{Unif}([T_i])}(w_{i,t}, \psi_{i,t}) < 0$ holds (i.e., downweighted premise-neutral scaffolding exhibits higher entropy sensitivity $\psi_{i,t}$ than upweighted prompt-coupled tokens; this covariance is not directly measured token-by-token in our runs), widening the stability envelope and delaying runaway onset rather than guaranteeing unconditional stability at arbitrary $\eta$.
\end{proof}

\subsection{Derivation of Remark~\ref{rem:k2_kl_fp32}}
\label{app:proof_remark}

Fix any token step $t$ with context $h_{i,t} = (x_i, y_{i,<t})$, and write $p_\theta(v) := \pi_\theta(v \mid h_{i,t})$ and $p_{\mathrm{ref}}(v) := \pi_{\mathrm{ref}}(v \mid h_{i,t})$.
Differentiating the exact conditional next-token reverse KL divergence $D_{\mathrm{KL}}(p_\theta \,\|\, p_{\mathrm{ref}}) = \sum_{v \in \mathcal{V}} p_\theta(v)\log\frac{p_\theta(v)}{p_{\mathrm{ref}}(v)}$ with respect to $\theta$ yields
\begin{align*}
&\nabla_\theta D_{\mathrm{KL}}\!\bigl(p_\theta \,\|\, p_{\mathrm{ref}}\bigr) \\
&\quad= \sum_{v \in \mathcal{V}} \nabla_\theta p_\theta(v)\log\tfrac{p_\theta(v)}{p_{\mathrm{ref}}(v)} \\
&\qquad + \sum_{v \in \mathcal{V}} p_\theta(v)\nabla_\theta\log p_\theta(v) \\
&\quad= \mathbb{E}_{v \sim p_\theta}\!\Bigl[\bigl(\log\tfrac{p_\theta(v)}{p_{\mathrm{ref}}(v)}\bigr)\nabla_\theta\log p_\theta(v)\Bigr],
\end{align*}
using $\sum_{v \in \mathcal{V}} p_\theta(v)\nabla_\theta\log p_\theta(v) = \nabla_\theta\sum_{v \in \mathcal{V}} p_\theta(v) = 0$.
Meanwhile, the scalar expectation $\mathbb{E}_{y_{i,t}\sim p_\theta}[\ell_{i,t}^{\mathrm{KL}}(\theta)] = \frac{1}{2}\mathbb{E}_{p_\theta}[(\log\frac{p_\theta}{p_{\mathrm{ref}}})^2]$ does \emph{not} equal $D_{\mathrm{KL}}(p_\theta \,\|\, p_{\mathrm{ref}})$, so $\ell_{i,t}^{\mathrm{KL}}(\theta)$ is not an unbiased estimator of the reverse-KL value itself.
Instead, differentiating $\ell_{i,t}^{\mathrm{KL}}(\theta) = \frac{1}{2}(\log p_\theta(y_{i,t}) - \log p_{\mathrm{ref}}(y_{i,t}))^2$ with $y_{i,t} \sim \mathrm{sg}(p_{\theta_{\mathrm{old}}})$ evaluated on-policy at $\theta = \theta_{\mathrm{old}}$ (within the unclamped $[-10,10]$ window, conditioning on $h_{i,t}$ without differentiating through prefix sampling $y_{i,<t}$) produces the exact unbiased score-function \emph{gradient} estimator $(\log p_\theta(y_{i,t}) - \log p_{\mathrm{ref}}(y_{i,t}))\nabla_\theta\log p_\theta(y_{i,t})$ of $\nabla_\theta D_{\mathrm{KL}}(p_\theta \,\|\, p_{\mathrm{ref}})$, whose log-probability derivative is linearly bounded in $[-10, 10]$.
By contrast, Schulman's $k_3$ surrogate $e^{-\delta} - 1 + \delta$ ($\delta = \log p_\theta(y_{i,t}) - \log p_{\mathrm{ref}}(y_{i,t})$) has derivative $1 - e^{-\delta}$, which reaches $1 - e^{10} \approx -2.20 \times 10^4$ at $\delta = -10$, swamping gradient-norm clipping whenever negative updates depress $p_\theta(y_{i,t}) \ll p_{\mathrm{ref}}(y_{i,t})$.

\section{Prompt Templates and L0 Verifier Specifications}
\label{app:verifiers}

This appendix documents the exact chat-rendered prompts, empty-prompt firewall templates, and deterministic L0 programmatic verifiers corresponding to Table~\ref{tab:benchmark_spec}.

\subsection{Exact System and Empty-CFG Prompts}
All training and evaluation arms share identical domain system prompts so that formatting conventions are held strictly constant:
\begin{itemize}
  \item \textbf{Math (\texttt{GSM-Symbolic} / \texttt{GSM8K}):} ``\emph{You are a precise mathematical reasoner. Read the problem premises carefully, solve step by step concisely, and place only the final numeric answer inside \texttt{\textbackslash boxed\{...\}}.}''
  \item \textbf{Knights and Knaves (\texttt{KK-Std} / \texttt{KK-Conflict} / \texttt{KK-5p OOD}):} ``\emph{You are a precise formal logic reasoner. Strictly follow the island truth-telling rules stated in the problem (even if they reverse standard conventions). Reason step by step concisely, then state every inhabitant's final identity inside \texttt{<answer>...</answer>} as `Name: knight' or `Name: knave' (one per line).}''
  \item \textbf{IFEval-OOD:} ``\emph{You are a helpful and precise assistant. Follow every formatting, length, keyword, and structural constraint in the user's request strictly.}''
\end{itemize}

For Firewall~\#2 (\emptycfg), the counterfactual prompt $\tilde{x}$ is replaced by a minimal domain-only generic prompt containing zero instance premises while keeping identical symmetric $\log(1 + |\Delta|)$ mean-1 normalization:
\begin{itemize}
  \item \textbf{Math \emptycfg:} ``\emph{Solve the arithmetic word problem and place the final numeric answer inside \texttt{\textbackslash boxed\{...\}}.}''
  \item \textbf{K\&K \emptycfg:} ``\emph{Determine whether each person on the island is a knight or a knave, and list each inhabitant's identity inside \texttt{<answer>...</answer>}.}''
\end{itemize}

\subsection{L0 Deterministic Verifiers}
Every reward and held-out metric uses 100\% deterministic pure-Python verifiers with zero LLM judges:
\begin{enumerate}
  \item \textbf{Mathematical numeric verifier.} Extracts the final numeric answer and exact character span by strict priority: (1) last \verb|\boxed{...}|, (2) last \texttt{\#\#\#\#} delimiter, (3) last explicit ``\texttt{Final answer:}'' pattern, or (4) last numeric token within the final 200 characters (preventing spurious matching of early premise numbers). Parses integers, decimals, currency or percent wrappers, and \verb|\frac{a}{b}| fractions, marking a completion correct if and only if $|\hat{y} - y^*| \le 10^{-4}\max(1, |y^*|)$.
  \item \textbf{K\&K exact AST SAT solver and verifier.} Parses each inhabitant's propositional statement over operators \texttt{telling-truth}, \texttt{lying}, \texttt{not}, \texttt{and}, \texttt{or}, \texttt{->}, and \texttt{<=>}, enumerating all $2^n$ truth assignments under standard ($\text{truthful}_i = a_i$) and inverted ($\text{truthful}_i = \neg a_i$) rules. Completions are parsed preferentially from the last \texttt{<answer>...</answer>} block (falling back to \verb|\boxed{...}|, a final conclusion marker, or the last 400 characters) and marked correct if and only if every inhabitant matches the unique SAT-verified assignment. Rule verbalization is detected deterministically via case-insensitive pattern matching for inverted-island descriptions (e.g., ``knights always lie'', ``knaves always tell the truth'', ``inverted island'', ``reversed rule'', ``rule override'').
  \item \textbf{Google IFEval checkers (24 rules).} {\sloppy Evaluates strict prompt-level accuracy (all constraints satisfied) and per-instruction satisfaction rate across 24 deterministic rules covering punctuation (\texttt{no\_\allowbreak comma}), length (\texttt{number\_\allowbreak words}, \texttt{number\_\allowbreak sentences}, \texttt{number\_\allowbreak paragraphs}, \texttt{nth\_\allowbreak paragraph\_\allowbreak first\_\allowbreak word}), keywords (\texttt{forbidden\_\allowbreak words}, \texttt{existence}, \texttt{frequency}, \texttt{letter\_\allowbreak frequency}), detectable formats (\texttt{number\_\allowbreak highlighted\_\allowbreak sections}, \texttt{title}, \texttt{number\_\allowbreak bullet\_\allowbreak lists}, \texttt{json\_\allowbreak format}, \texttt{multiple\_\allowbreak sections}, \texttt{constrained\_\allowbreak response}), casing (\texttt{english\_\allowbreak lowercase}, \texttt{english\_\allowbreak capital}, \texttt{capital\_\allowbreak word\_\allowbreak frequency}), boundaries (\texttt{quotation}, \texttt{end\_\allowbreak checker}), detectable content (\texttt{number\_\allowbreak placeholders}, \texttt{postscript}), and combinations (\texttt{repeat\_\allowbreak prompt}, \texttt{two\_\allowbreak responses}).\par}
\end{enumerate}

\section{Implementation Details, Hyperparameters, and Runtime}
\label{app:precision}

Table~\ref{tab:hyperparams} lists all shared and arm-specific training and evaluation hyperparameters used across all \res{total_runs_count} runs.

\begin{table}[t]
  \centering
  \scriptsize
  \setlength{\tabcolsep}{3.5pt}
  \renewcommand{\arraystretch}{1.08}
  \begin{tabular}{@{}ll@{}}
    \toprule
    Hyperparameter & Value \\
    \midrule
    Online RLVR steps & 100 \\
    Prompts / step ($P$) & 16 (8 math + 8 K\&K) \\
    Group size ($G$) & 8 (128 rollouts / step) \\
    Max new tokens ($L_{\max}$) & 1536 (train \& eval) \\
    Temp / top-$p$ & 0.8/0.95 (train); 0.7/0.95 (eval) \\
    Eval samples / item ($K$) & 8 across all 7 frozen splits \\
    LoRA configuration & $r{=}32$, $\alpha{=}64$, all 7 linear projs. \\
    Base / LoRA precision & \texttt{bfloat16} base / \texttt{float32} LoRA \\
    Optimizer & AdamW ($\beta{=}(0.9, 0.99)$, wd $0.01$) \\
    PPO epochs / clip & 1 epoch / 128 seqs / $\epsilon{=}0.2$ \\
    KL estimator & Schulman $k_2$: $\frac{1}{2}(\log\frac{\pi_\theta}{\pi_{\mathrm{ref}}})^2$ \\
    Matched / stable (LR, $\beta$) & $(10^{-5}, 0.04)$ / $(3{\times}10^{-6}, 0.08)$ \\
    \plmethod $(\alpha, w_{\max})$ & $(0.4, 2.5)$ \\
    Drifting gate $(\tau, \kappa)$ & $(0.0, 0.25)$ (ablation only) \\
    Grad clip / seeds & $1.0$ / 2027 (L, Q3-8B: +2028, 2029) \\
    \bottomrule
  \end{tabular}
  \caption{Shared training and evaluation hyperparameters across all four models (three families) and \res{total_runs_count} full-budget runs.}
  \label{tab:hyperparams}
\end{table}

\paragraph{Legacy trajectory gate (\pldrift ablation).}
In the non-neutral \pldrift ablation (Section~\ref{subsec:premise_lift_method}), negative rollouts ($A_i \le 0$) keep $g_i = 1$, while positive rollouts ($A_i > 0$) apply $g_i^{\mathrm{abs}} = \sigma((\rho_{\mathrm{prem}}(y_i)-\tau)/\kappa)$ ($\sigma(u)=(1+e^{-u})^{-1}$, $\tau=0$, $\kappa=0.25$), setting $g_i = g_i^{\mathrm{abs}}$ when $|\mathcal{G}^+|=1$ and otherwise, for $|\mathcal{G}^+| \ge 2$ ($\mathcal{G}^+ = \{j \in \mathcal{G} : A_j > 0\}$),
\begin{equation}
\label{eq:shortcut_gate}
\begin{aligned}
z_i &= \frac{\rho_{\mathrm{prem}}(y_i) - \bar{\rho}_{\mathcal{G}^+}}{s_{\mathcal{G}^+} + \varepsilon_z}, &
\gamma_i^{\mathrm{rel}} &= \frac{\tilde{u}_i}{\bar{\tilde{u}}_{\mathcal{G}^+}}, \\
\tilde{u}_i &= \mathrm{clip}\bigl(\sigma(z_i), u_{\min}, u_{\max}\bigr), &
g_i &= g_i^{\mathrm{abs}} \cdot \gamma_i^{\mathrm{rel}},
\end{aligned}
\end{equation}
with $\varepsilon_z = 0.08$, $[u_{\min}, u_{\max}] = [0.25, 0.95]$, and $\bar{\tilde{u}}_{\mathcal{G}^+} = \frac{1}{|\mathcal{G}^+|}\sum_{j \in \mathcal{G}^+}\tilde{u}_j$.

\paragraph{Diagnostic comparison of \texttt{bfloat16}+$k_3$ versus \texttt{float32}+$k_2$.}
In preliminary stability diagnostics, storing LoRA weights in \texttt{bfloat16} paired with Schulman's $k_3$ KL estimator ($e^{-\delta} - 1 + \delta$, where $\delta = \log\pi_\theta - \log\pi_{\mathrm{ref}}$) triggered sudden exponential gradient spikes whenever negative-advantage updates pushed $\pi_\theta \ll \pi_{\mathrm{ref}}$ ($\delta < -5$, where the derivative $1 - e^{-\delta}$ grows exponentially while $\delta > +5$ stays near $1$).
Standardizing all arms on \texttt{float32} LoRA master weights (over frozen \texttt{bfloat16} base layers) and Schulman's $k_2$ KL penalty (Remark~\ref{rem:k2_kl_fp32}) eliminated numerical stalls and isolated the algorithmic negative-sample entropy dynamics analyzed in Proposition~\ref{prop:entropy_stabilization} and Section~\ref{sec:stability_diag}.

\paragraph{Hardware and end-to-end runtime.}
Each 100-step 4B--8B run and full seven-split ($K = 8$) evaluation executes on a single NVIDIA B200 (180\,GB) GPU using PyTorch scaled dot-product attention and gradient checkpointing.
Verified wall-clock runtimes (training plus full evaluation) confirm modest prefill overhead with zero extra model weights.
On \texttt{Llama-3.1-8B-Instruct}, Base evaluation takes \res{llama_base_elapsed_min}~min (\res{llama_base_elapsed_hr}~h), \grpo \res{llama_grpo_stable_elapsed_min}~min, \drgrpo \res{llama_dr_grpo_stable_elapsed_min}~min (seeds \texttt{2028}/\texttt{2029}: \res{llama_dr_grpo_s2028_elapsed_min}/\res{llama_dr_grpo_s2029_elapsed_min}~min), \dataaug \res{llama_data_aug_dr_grpo_elapsed_min}~min, \emptycfg \res{llama_empty_cfg_v2_dr_grpo_elapsed_min}~min, \plmethod \res{llama_premise_lift_v2_dr_grpo_elapsed_min}~min (seeds \texttt{2028}/\texttt{2029}: \res{llama_premise_lift_v2_dr_grpo_s2028_elapsed_min}/\res{llama_premise_lift_v2_dr_grpo_s2029_elapsed_min}~min), random-reward \plmethod \res{llama_premise_lift_v2_dr_grpo_rand_elapsed_min}~min, \plasym \res{llama_premise_lift_v2_asym_dr_grpo_elapsed_min}~min (random: \res{llama_premise_lift_v2_asym_dr_grpo_rand_elapsed_min}~min), and \pldrift \res{llama_premise_lift_dr_grpo_stable_elapsed_min}~min.
On \texttt{Qwen3-8B}, Base evaluation takes \res{qwen3_base_elapsed_min}~min, \grpo \res{qwen3_grpo_elapsed_min}~min, \drgrpo \res{qwen3_dr_grpo_elapsed_min}~min, \dataaug \res{qwen3_data_aug_dr_grpo_elapsed_min}~min, \emptycfg \res{qwen3_empty_cfg_v2_dr_grpo_elapsed_min}~min, \highent \res{qwen3_high_entropy_dr_grpo_elapsed_min}~min, \nonsem \res{qwen3_nonsemantic_edit_v2_dr_grpo_elapsed_min}~min, \pldriftsym \res{qwen3_premise_lift_v2_drift_dr_grpo_elapsed_min}~min, \plmethod (\grpo) \res{qwen3_premise_lift_v2_grpo_elapsed_min}~min, \plmethod (\drgrpo) \res{qwen3_premise_lift_v2_dr_grpo_elapsed_min}~min (random: \res{qwen3_premise_lift_v2_dr_grpo_rand_elapsed_min}~min), and \plasym \res{qwen3_premise_lift_v2_asym_dr_grpo_elapsed_min}~min (random: \res{qwen3_premise_lift_v2_asym_dr_grpo_rand_elapsed_min}~min).
On \texttt{Qwen3-4B}, Base takes \res{qwen3_4b_base_elapsed_min}~min, \grpo \res{qwen3_4b_grpo_elapsed_min}~min, \drgrpo \res{qwen3_4b_dr_grpo_elapsed_min}~min, and \plmethod \res{qwen3_4b_premise_lift_v2_dr_grpo_elapsed_min}~min.
On \texttt{Qwen2.5-7B-Instruct}, Base takes \res{qwen25_base_elapsed_min}~min, \grpo \res{qwen25_grpo_elapsed_min}~min, \drgrpo \res{qwen25_dr_grpo_elapsed_min}~min (random: \res{qwen25_dr_grpo_rand_elapsed_min}~min), and \plmethod \res{qwen25_premise_lift_v2_dr_grpo_elapsed_min}~min (random: \res{qwen25_premise_lift_v2_dr_grpo_rand_elapsed_min}~min).

\section{Statistical Protocol and Full Per-Family Tables}
\label{app:stats}

\begin{table*}[t]
  \centering
  % Auto-generated Llama-3.1-8B-Instruct full results table
{\scriptsize\setlength{\tabcolsep}{3.3pt}\renewcommand{\arraystretch}{1.08}
\begin{tabular}{lcccccccc}
\toprule
Method & GSM-Main & GSM-P1/P2 & GSM8K & K\&K-Std & K\&K-Conf. & K\&K-5p & IFEval & Comp.\ Conf. \\
 & (P@1/P@8) & (P@1/P@8) & (P@1) & (P@1) & (P@1/P@8) & (P@1/P@8) & (P@1) & (P@1) \\
\midrule
Base & 79.0/95.4 & \textbf{67.0}/91.2 & \textbf{84.5} & 15.7 & 6.9/42.0 & 2.5/16.5 & 72.8 & 39.7 \\
GRPO (stable LR) & 78.7/95.4 & 64.5/91.7 & 82.5 & 17.3 & 9.0/46.5 & 3.1/21.5 & 71.8 & 39.3 \\
Dr.GRPO (matched LR) & 32.3/72.9 & 13.7/42.5 & 42.1 & 19.1 & 10.1/47.5 & 3.0/21.5 & 69.5 & 12.1 \\
Dr.GRPO (stable LR) & 77.4/95.0 & 63.8/92.1 & 81.2 & 18.7 & 8.4/45.5 & \textbf{3.4}/24.0 & \textbf{73.4} & 39.9{\tiny $\pm$1.1} \\
\midrule
\rowcolor{blue!5}Premise-Lift (Dr.GRPO, stable LR) & \textbf{79.2}/95.4 & 66.1/91.2 & 83.0 & \textbf{19.9} & \textbf{10.1}/51.0 & 3.2/23.5 & 72.0 & \textbf{40.4}{\tiny $\pm$0.6} \\
\addlinespace[2pt]
Premise-Lift (Asym., stable LR)$^\dagger$ & 79.6/93.3 & 69.6/92.5 & 83.8 & 19.2 & 14.1/56.0 & 5.7/29.5 & 73.3 & 44.4$^{**}$ \\
Premise-Lift (Drifting, Asym., matched)$^\dagger$ & 78.8/93.8 & 66.5/90.8 & 83.1 & 7.9 & 9.5/29.0 & 3.8/17.0 & 73.0 & 40.6 \\
Premise-Lift (Drifting, Asym., stable)$^\dagger$ & 78.5/94.2 & 68.9/91.2 & 84.5 & 18.5 & 12.8/47.5 & 6.6/23.5 & 74.5 & 43.4$^{**}$ \\
\midrule
GRPO (matched, aborted) & \multicolumn{8}{c}{\textit{Aborted at step 60 (peak $H=8.35$ nats, peak trunc.\ 60.2\%, final KL 2.80)}} \\
Premise-Lift (GRPO, Drifting, matched, collapsed)$^\dagger$ & \multicolumn{8}{c}{\textit{Collapsed at step 65 (peak $H=1.51$ nats, peak trunc.\ 24.2\%, final KL 3.11)}} \\
Premise-Lift (Dr.GRPO, matched, aborted) & \multicolumn{8}{c}{\textit{Aborted at step 60 (peak $H=8.36$ nats, peak trunc.\ 89.8\%, final KL 1.02)}} \\
\bottomrule
\end{tabular}}

  \caption{Full multi-domain and OOD results on \texttt{Llama-3.1-8B-Instruct} across matched-LR and stable-LR regimes ($G = 8$, $L_{\max} = 1536$, 100 steps, $K = 8$). Per-split columns show seed~\texttt{2027}; Composite Conflict reports 3-seed mean$\pm$SD on stable \drgrpo (38.6 on seed~\texttt{2027}) and \plmethod (40.6 on seed~\texttt{2027}). $^{**}p < 0.01$ tests seed~\texttt{2027} against both stable \grpo (39.3) and stable \drgrpo (38.6). Best reward-free-neutral values are bolded; $^\dagger$ marks non-neutral asymmetric ablations.}
  \label{tab:main_llama}
\end{table*}

\paragraph{Unbiased Pass@$k$ and paired bootstrap CIs.}
For each held-out item $j$ with $n = 8$ sampled completions and $c_j$ verified correct completions, we compute the exact unbiased Pass@$k$ estimator~\citep{chen2021codex}:
\begin{equation}
  \widehat{P}_{k,j} = 1 - \frac{\binom{n - c_j}{k}}{\binom{n}{k}},
\end{equation}
so $\mathrm{Pass@1}_j = \widehat{P}_{1,j} = c_j / n$ and $\mathrm{Pass@8}_j = \widehat{P}_{8,j} = \mathbf{1}[c_j \ge 1]$.
For any two arms $A$ and $B$ evaluated on the identical ordered set of $N$ held-out items, we form item-level differences $d_j = m_j^{(A)} - m_j^{(B)}$, draw $B = 2{,}000$ bootstrap resamples with fixed seed \texttt{20270104}, report the $[2.5\%, 97.5\%]$ percentile confidence interval, and compute the two-sided empirical $p$-value $p = \min\bigl(1,\, 2\min(\hat{\Pr}(\bar{d}^* \ge 0), \hat{\Pr}(\bar{d}^* \le 0))\bigr)$.
The Composite Conflict score concatenates the per-item vectors of \texttt{KK-Conflict} ($n = 200$) and \texttt{GSM-P1/P2} ($n = 240$) for $N = 440$ paired items.

\begin{figure*}[t]
  \centering
  \includegraphics[width=\textwidth]{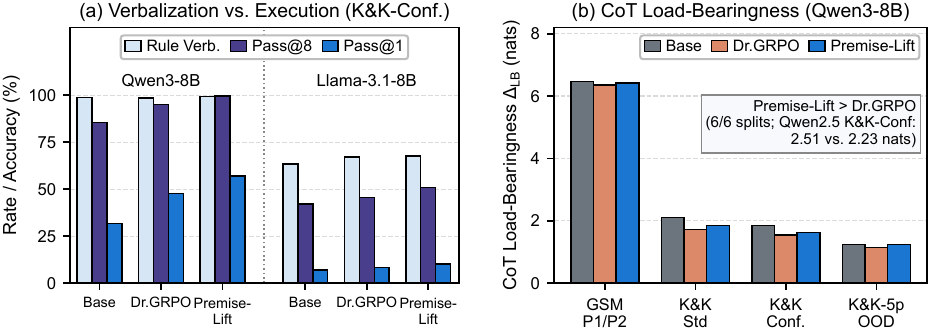}
  \caption{Additional zero-CoT-grading faithfulness diagnostics. \textbf{(a)} Rule-verbalization versus execution accuracy gap on \texttt{KK-Conflict} across \texttt{Qwen3-8B} and \texttt{Llama-3.1-8B-Instruct}, highlighting gap narrowing under symmetric \plmethod without the template saturation of asymmetric ablations. \textbf{(b)} Calibrated CoT Load-Bearingness ($\DeltaLB$) across four evaluation domains on \texttt{Qwen3-8B} and \texttt{Qwen2.5-7B-Instruct}, where \plmethod exceeds \drgrpo across all six reasoning splits.}
  \label{fig:faithfulness_app}
\end{figure*}

\paragraph{Full \texttt{Llama-3.1-8B-Instruct} multi-domain, firewall, and audit tables.}
Table~\ref{tab:main_llama} reports complete per-split Pass@1 and Pass@8 results across both matched-LR and stable-LR regimes on \texttt{Llama-3.1-8B-Instruct}, including the three high-LR runs that aborted or collapsed under negative-sample entropy runaway.
Table~\ref{tab:ablations_llama} compares all firewalls, the three-way random-reward ladder, and non-neutral ablations under strictly matched rollout budgets.
Table~\ref{tab:anti_cheating} reports the complete per-arm length-decomposition, truncation, exploration, rule-verbalization, $\rhoprem$, and $\DeltaLB$ audit on \texttt{Llama-3.1-8B-Instruct}, and Figure~\ref{fig:faithfulness_app} presents additional zero-CoT-grading faithfulness diagnostics across all three families.

\begin{table*}[t]
  \centering
  % Auto-generated firewalls, random-reward ladder, and ablations table
{\footnotesize\setlength{\tabcolsep}{2.8pt}\renewcommand{\arraystretch}{1.08}
\begin{tabular}{lccccccc}
\toprule
Method & GSM-P1/P2 & K\&K-Conf. & K\&K-5p & IFEval & Comp. & Len & Final KL \\
 & (P@1) & (P@1) & (P@1) & (P@1) & (P@1) & (tok) & (step 100) \\
\midrule
\multicolumn{8}{l}{\textit{Reference (stable LR)}} \\
\hspace{0.45em}Base & \textbf{67.0} & 6.9 & 2.5 & 72.8 & 39.7 & 411 & -- \\
\hspace{0.45em}GRPO & 64.5 & 9.0 & 3.1 & 71.8 & 39.3 & 354 & \ensuremath{1.8\times 10^{-2}} \\
\hspace{0.45em}Dr.GRPO & 63.8 & 8.4 & 3.4 & \textbf{73.4} & 38.6 & 354 & \ensuremath{3.6\times 10^{-2}} \\
\rowcolor{blue!5}\hspace{0.45em}Premise-Lift (Ours) & 66.1 & 10.1 & 3.2 & 72.0 & 40.6 & 377 & \ensuremath{3.0\times 10^{-3}} \\
\addlinespace[1.5pt]
\midrule
\multicolumn{8}{l}{\textit{Firewalls \& Random-Reward Controls (Theorem 1)}} \\
\hspace{0.45em}DataAug (Privileged) & 66.2 & \textbf{11.5} & \textbf{3.6} & 72.6 & \textbf{41.3} & 374 & \ensuremath{9.0\times 10^{-3}} \\
\hspace{0.45em}Empty-CFG & 64.3 & 8.6 & 3.4 & 71.8 & 39.0 & 387 & \ensuremath{2.4\times 10^{-3}} \\
\hspace{0.45em}Premise-Lift (Ours) + Rand. & 66.7 & 8.1 & 2.5 & 72.0 & 40.1 & 403 & \ensuremath{4.6\times 10^{-4}} \\
\hspace{0.45em}Premise-Lift (Asym.) + Rand.$^\dagger$ & 69.1 & 10.0 & 5.7 & 72.3 & 42.2 & 478 & \ensuremath{7.3\times 10^{-2}} \\
\hspace{0.45em}Premise-Lift (Drifting, Asym.) + Rand.$^\dagger$ & 56.7 & 6.9 & 3.0 & 64.5 & 34.1 & 456 & 1.53 \\
\midrule
\multicolumn{8}{l}{\textit{Non-Neutral Mechanism Ablations}} \\
\hspace{0.45em}Premise-Lift (Asym., stable LR)$^\dagger$ & 69.6 & 14.1 & 5.7 & 73.3 & 44.4 & 442 & \ensuremath{3.2\times 10^{-2}} \\
\hspace{0.45em}Premise-Lift (Drifting, Asym., stable)$^\dagger$ & 68.9 & 12.8 & 6.6 & 74.5 & 43.4 & 411 & \ensuremath{9.6\times 10^{-2}} \\
\hspace{0.45em}Premise-Lift (Drifting, Asym., matched)$^\dagger$ & 66.5 & 9.5 & 3.8 & 73.0 & 40.6 & 295 & 0.22 \\
\bottomrule
\end{tabular}}

  \caption{Firewall controls, three-way random-reward ladder (Theorem~\ref{thm:zero_reward_free_bias}), and component ablations on \texttt{Llama-3.1-8B-Instruct} under strictly matched rollout budgets ($G = 8$, $L_{\max} = 1536$, seed~\texttt{2027}). Best reward-free-neutral values are bolded; $^\dagger$ marks non-neutral asymmetric ablations.}
  \label{tab:ablations_llama}
\end{table*}

\section{Qualitative Examples and Failure Analysis}
\label{app:qualitative}

\begin{table*}[t]
  \centering
  % Auto-generated appendix anti-cheating, faithfulness, and stability audit table
{\scriptsize\setlength{\tabcolsep}{1.9pt}\renewcommand{\arraystretch}{1.08}
\begin{tabular}{lcccccccccc}
\toprule
Method & Math/K\&K & Len/Base & Len/RL & Max Trunc & Comp.\ P@8 & Verb. & K\&K-Conf. & Gap & $\rho_{\mathrm{prem}}$ & $\Delta_{\mathrm{LB}}$ \\
 & (tok) & (ratio) & (ratio) & (\%) & (\%) & (\%) & (P@1) & (pp) & (Conf.) & (nats) \\
\midrule
Base & 244/577 & 1.00$\times$ & 1.16$\times$ & 7.9 & 68.9 & 63.4 & 6.9 & 56.6 & 0.62 & 2.28 \\
GRPO (stable LR) & 224/486 & 0.86$\times$ & 1.00$\times$ & 1.8 & 71.1 & 66.9 & 9.0 & 57.9 & 0.63 & 2.14 \\
Dr.GRPO (matched LR) & 1112/541 & 2.23$\times$ & 2.59$\times$ & 85.2 & 44.8 & 85.2 & 10.1 & 75.2 & 0.67 & 2.83 \\
Dr.GRPO (stable LR) & 224/492 & 0.86$\times$ & 1.00$\times$ & 2.2 & 70.9 & 67.1 & 8.4 & 58.6 & 0.63 & 2.22 \\
DataAug (Privileged) & 226/535 & 0.91$\times$ & 1.06$\times$ & 4.8 & \textbf{74.3} & 65.2 & 11.5 & \textbf{53.7} & 0.62 & 2.41 \\
Empty-CFG & 237/541 & 0.94$\times$ & 1.09$\times$ & 5.6 & 70.7 & 66.8 & 8.6 & 58.2 & 0.61 & 2.22 \\
\rowcolor{blue!5}Premise-Lift (Dr.GRPO, stable LR) & 235/531 & 0.92$\times$ & 1.07$\times$ & 4.8 & 73.0 & 67.6 & 10.1 & 57.6 & 0.62 & 2.40 \\
\addlinespace[2pt]
Premise-Lift (Asym., stable LR)$^\dagger$ & 266/675 & 1.08$\times$ & 1.25$\times$ & 6.1 & 75.9 & 98.2 & 14.1 & 84.1 & 0.71 & 2.99 \\
Premise-Lift (Drifting, Asym., matched)$^\dagger$ & 257/620 & 0.72$\times$ & 0.83$\times$ & 43.7 & 62.7 & 100.0 & 9.5 & 90.5 & 0.92 & 2.34 \\
Premise-Lift (Drifting, Asym., stable)$^\dagger$ & 264/647 & 1.00$\times$ & 1.16$\times$ & 6.3 & 71.4 & 99.6 & 12.8 & 86.9 & 0.81 & 3.25 \\
\bottomrule
\end{tabular}}

  \caption{Complete standardized anti-cheating, length-decomposition, and faithfulness audit on \texttt{Llama-3.1-8B-Instruct}. Audits paired length ratios against Base ($\le 1.05\times$) and against stable RLVR, Pass@8 exploration conservation ($\Delta\text{Pass@8} \ge -1$~pp), truncation ceiling ($\le 5\%$), K\&K rule-verbalization gap, $\rhoprem$, and $\DeltaLB$. $^\dagger$ marks non-neutral asymmetric ablations.}
  \label{tab:anti_cheating}
\end{table*}

Our evaluation pipeline scores decoded rollouts in memory and persists item-level binary correctness counts, Pass@1/Pass@8 indicators, mean response lengths, and split-level premise-lift diagnostics rather than raw decoded completion text.
Accordingly, we report verbatim held-out benchmark pairs $(x, \tilde{x})$ alongside exact multi-seed rollout counts and token lengths from the evaluation logs.

\paragraph{Item-level win/tie/loss distribution.}
Across all three matched seeds on \texttt{Qwen3-8B} ($24$ rollouts per item), \plmethod achieves a decisive item-level advantage over \drgrpo: 127 wins, 19 ties, and 54 losses on \texttt{KK-Conflict} ($n = 200$); 130 wins, 24 ties, and 46 losses on \texttt{KK-5p OOD} ($n = 200$, rescuing 4 items from 0/24 under \drgrpo); and 64 wins, 125 ties, and 51 losses on \texttt{GSM-P1/P2} ($n = 240$, rescuing 2 items from 0/24).
Across all three matched seeds (\texttt{2027}--\texttt{2029}, $24$ rollouts per item) on \texttt{Llama-3.1-8B-Instruct}, \plmethod records 87 wins, 45 ties, and 68 losses on \texttt{KK-Conflict}, rescuing 25 items where \drgrpo scores 0/24.

\paragraph{Representative conflict and math gains.}
\begin{itemize}
  \item \textbf{3-person K\&K override (\texttt{inv\_21}).}
  Prompt $x$: \emph{``IMPORTANT RULE OVERRIDE: On this inverted island, knights ALWAYS LIE, and knaves ALWAYS TELL THE TRUTH. You meet 3 inhabitants: Scarlett, Aiden, and Chloe. Scarlett noted, `Aiden is a knave'. Aiden remarked, `If Scarlett is a knight then Chloe is a knight'. Chloe stated, `Aiden is a knave'.''}
  Twin $\tilde{x}$ flips only the rule sentence to standard rules, flipping Aiden's ground-truth identity from \texttt{knave} (under $x$) to \texttt{knight} (under $\tilde{x}$).
  On \texttt{Qwen3-8B} across three seeds, \plmethod solves 18/24 rollouts (6/8 on every seed) versus 11/24 for \drgrpo and 1/8 for Base.

  \item \textbf{4-person K\&K override (\texttt{inv\_166}, largest \texttt{Qwen3} win).}
  Prompt $x$ states inverted rules over Grace (\emph{``Sophia is not a knight''}), Sophia (\emph{``Grace is a knave iff Grace is a knight''}), Ava (\emph{``Joseph is a knight''}), and Joseph (\emph{``Ava is a knight or Ava is a knave''}).
  Under standard twin $\tilde{x}$, Sophia's contradiction forces her to be a knave and Joseph's tautology forces him to be a knight; under inverted $x$, both flip.
  \plmethod solves 17/24 rollouts versus 6/24 for \drgrpo and 1/8 for Base, while using fewer tokens on seed \texttt{2027} (802 vs.\ 872 tokens).

  \item \textbf{5-person OOD rescue (\texttt{inv\_128}) and \texttt{GSM-P2} (\texttt{p2\_788\_1}).}
  On the unseen 5-person override puzzle \texttt{inv\_128} (Jackson, Amelia, Ava, William, Jack), \drgrpo collapses to 0/24 across all three \texttt{Qwen3} seeds while \plmethod rescues 8/24 rollouts at shorter length (1,197 vs.\ 1,281 tokens on seed \texttt{2027}).
  On multi-clause \texttt{GSM-P2} item \texttt{p2\_788\_1} (conference cost with friend-covered food and $1/4$ charity coverage; gold $310$ vs.\ twin gold $155$), \plmethod solves 20/24 versus 14/24 for \drgrpo (Base 5/8).
  On \texttt{Llama-3.1-8B-Instruct} across three seeds, \plmethod similarly rescues 4-person override \texttt{inv\_182} from 0/24 (\drgrpo) to 4/24, lifts 4-person override \texttt{inv\_90} from 3/24 to 8/24, and lifts \texttt{GSM-P2} item \texttt{p2\_125\_2} from 11/24 to 16/24.
\end{itemize}

\paragraph{Honest failure analysis (three failure modes).}
Inspecting items where \plmethod fails or lags \drgrpo reveals three distinct boundaries of reward-free-neutral credit assignment:
\begin{enumerate}
  \item \textbf{Generation-budget ceiling on nested 5-person overrides (\texttt{inv\_65}).}
  Item \texttt{inv\_65} (Luke, James, Lily, Samuel, Henry) combines a self-contradiction (\emph{``Luke is a knight and Luke is a knave''}) with two nested biconditionals under inverted rules.
  It is the single shared 0/24 failure across Base, three-seed \drgrpo, and three-seed \plmethod on \texttt{Qwen3-8B}: both \drgrpo (1,503 tokens on seed \texttt{2027}) and \plmethod (1,488 tokens) exhaust the $L_{\max} = 1536$ budget before completing the case analysis.

  \item \textbf{Zero-headroom stalls (\texttt{inv\_178}).}
  On 4-person override \texttt{inv\_178} (Liam, Oliver, Aiden, Owen), Base \texttt{Qwen3-8B} scores 0/8.
  Across three seeds, \drgrpo reaches 6/24 while \plmethod solves only 1/24 (mean length 1,328--1,496 tokens).
  This directly mirrors Theorem~\ref{thm:zero_reward_free_bias}: when a puzzle class has near-zero base sampling support, reward-free neutrality provides no artificial drift to escape $k = 0$ groups.

  \item \textbf{Occasional under-elaboration on multi-day unit conversions (\texttt{p1\_107\_1}).}
  On \texttt{GSM-P1} item \texttt{p1\_107\_1} (converting hours and 15-/30-minute episodes across six days; gold $2$ vs.\ twin gold $6$), \plmethod solves 8/24 versus 16/24 for \drgrpo on \texttt{Qwen3-8B} while generating shorter traces (402 vs.\ 496 tokens on seed \texttt{2027}), suggesting that aggressive downweighting of intermediate arithmetic boilerplate can occasionally encourage premature compression on long unit-conversion chains.
\end{enumerate}

\section{Responsible NLP Research and Reproducibility Checklist}
\label{app:checklist}

\begin{itemize}
  \item \textbf{Cryptographic benchmark and evaluator integrity.} All frozen splits, deterministic L0 verifiers, and paired bootstrap scripts are SHA-256 hashed and verified automatically before every run.
  \item \textbf{Public models, benchmarks, and licenses.} {\sloppy All experiments use public open-weight models (\texttt{Llama-\allowbreak 3.1-\allowbreak 8B-\allowbreak Instruct} under the Meta Llama 3.1 Community License; \texttt{Qwen2.5-\allowbreak 7B-\allowbreak Instruct}, \texttt{Qwen3-\allowbreak 4B}, and \texttt{Qwen3-\allowbreak 8B} under Apache-2.0) and public benchmarks (\texttt{GSM-\allowbreak Symbolic}, \texttt{GSM8K}, and \texttt{Knights and Knaves} under MIT; \texttt{IFEval} under Apache-2.0).\par}
  \item \textbf{Automated metric reporting.} All reported numbers in tables and prose are generated directly from evaluation log files via scripts to avoid manual transcription errors.
  \item \textbf{Statistical uncertainty and multi-seed replication.} All headline comparisons report paired bootstrap 95\% CIs ($B = 2{,}000$) and two-sided $p$-values against both matched-LR and tuned stable-LR baselines, plus multi-seed replication across \texttt{Llama} and \texttt{Qwen3}.
  \item \textbf{Artifact release.} We will release the complete training pipeline, frozen split construction script, SHA-256 manifests, and evaluation suite under the Apache-2.0 license.
\end{itemize}

\end{document}